\documentclass[11pt]{article}

\newcommand{\oursname}{RepresentationBench}
\newcommand{\ours}{\textsc{\oursname}}

\usepackage[preprint]{acl}

\usepackage{times}
\usepackage{latexsym}
\usepackage[T1]{fontenc}
\usepackage[utf8]{inputenc}
\usepackage{microtype}
\usepackage{inconsolata}
\usepackage{graphicx}
\usepackage{booktabs,multirow,array,tabularx}
\usepackage{amsmath,amssymb,amsfonts}
\usepackage{xcolor}
\usepackage{colortbl}
\usepackage{xfp}
\usepackage{pifont}
\usepackage{algorithm}
\usepackage{algpseudocode}
\usepackage{placeins}
\usepackage{enumitem}
\usepackage{xurl}
\setlist[itemize]{leftmargin=1.0em,itemsep=1pt,topsep=2pt,parsep=0pt}
\newcommand{\spec}{\mathcal{S}}
\newcommand{\SR}{\mathrm{SR}}
\definecolor{okgreen}{HTML}{1A9641}
\definecolor{nored}{HTML}{D7301F}
\definecolor{oursbg}{HTML}{E6F0FB}
\definecolor{avgbg}{HTML}{F2F5F9}
\newcommand{\cmark}{\textcolor{okgreen}{\ding{51}}}
\newcommand{\xmark}{\textcolor{nored}{\ding{55}}}
\definecolor{heat}{HTML}{5FA2EE}
\definecolor{negc}{HTML}{E8544E}
\definecolor{posc}{HTML}{2BB39A}
\newcommand{\hm}[1]{\cellcolor{heat!\fpeval{round(0.5*(#1))}!white}#1}
\newcommand{\hmb}[1]{\cellcolor{heat!\fpeval{round(0.5*(#1))}!white}\textbf{#1}}
\newcommand{\hf}[2]{\cellcolor{heat!\fpeval{round(50*(#1)/(#2))}!white}#1/#2}
\newcommand{\ci}[2]{\,{\scriptsize\color[HTML]{767676}[#1,\,#2]}}
\newcommand{\heattable}{\setlength{\aboverulesep}{0pt}\setlength{\belowrulesep}{0pt}\renewcommand{\arraystretch}{1.28}}
\newcommand{\hd}[1]{{\renewcommand{\arraystretch}{0.92}\begin{tabular}[b]{@{}c@{}}#1\end{tabular}}}
\newcommand{\Read}{\textsc{Read}}
\newcommand{\Write}{\textsc{Write}}
\newcommand{\Repair}{\textsc{Repair}}
\newcommand{\Judge}{\textsc{Judge}}

\title{Beyond Source Code: Can Language Models Program Raw Representations?}
\author{
  Haiwen Yi\thanks{Equal contribution.} \\
  University of Toronto \\
  Canada
  \And
  Xinyuan Song\footnotemark[1]\thanks{Corresponding author.} \\
  Emory University \\
  United States
}

\begin{document}
\maketitle

\begin{abstract}
Language models now write source code fluently, but computers work with machine instructions, network weights, binary files, and encoded data, which toolchains produce from code. A growing line of work suggests that models can bypass these toolchains and program raw representations directly. It remains unclear whether such successes come from the rules of a representation or from formats recalled from pretraining, and whether the resulting artifacts actually work. We introduce \ours{}, a benchmark in which models read, write, and repair ten families of raw representations, from network weights and virtual-machine bytecode to executables, images, and text encodings. Every item uses a freshly sampled format, matched interventions change one factor at a time, and independent validators check structure and behavior on sealed hidden tests. Seven frontier models follow the rules stated in the prompt: freshly randomized formats are as easy as familiar ones, and answers on identical bytes change exactly when the rules do. However, they often fail to build exact artifacts: executables run but compute the wrong function, and images decode but carry invalid checksums. Feedback from validators repairs most of these failures. Following a specification and building an exact artifact are separate abilities, and evaluations should measure both. Our code is available at \url{https://github.com/Hik289/representation_programmer.git}.
\end{abstract}

\vspace{-0.5em}
\section{Introduction}
\label{sec:intro}
\vspace{-0.5em}

{\looseness=1\parfillskip=0pt plus 0.5\linewidth Computers do not run source code. They execute machine instructions, load network weights, decode binary files, and exchange encoded messages, and a toolchain of compilers, assemblers, encoders, and training loops turns the code that people write into the bytes that machines consume. Language models are now fluent on the source-code side, writing and repairing programs at scale \citep{chen2021evaluating,austin2021program,li2022competition,roziere2023codellama}, and with tools they hand the remaining computation to interpreters \citep{gao2023pal,schick2023toolformer}. A recent line of work asks whether models can also work directly on the machine side, without a toolchain. Frontier models have been reported to read and write the weights of small networks \citep{takehi2026weightspace}, to install new behavior through targeted weight edits \citep{hu2026exploring,li2026weightcode}, and to inspect, patch, and write executables byte by byte \citep{xenos2026machinecode,chacon2026executables}, while byte-level models learn from raw files without tokenization \citep{xue2022byt5,horton2024bytes,wu2024bgpt}.\par}

\begin{figure*}[t]
\centering
\includegraphics[width=\textwidth]{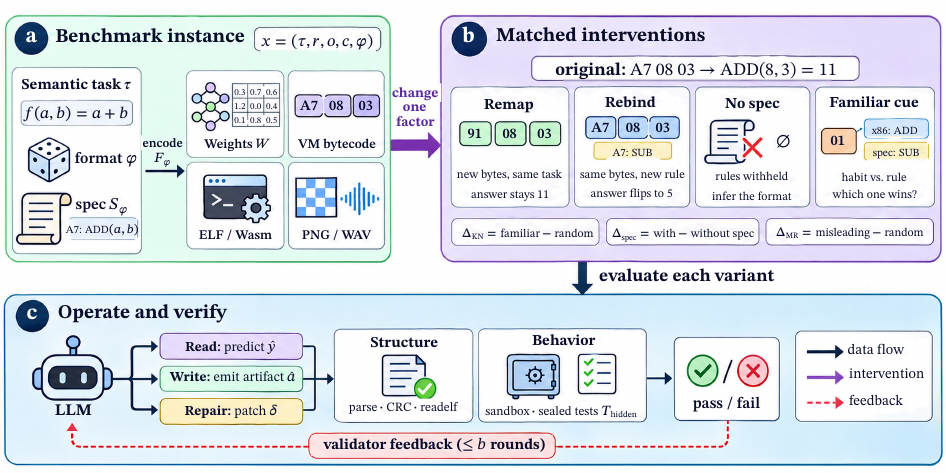}
\vspace{-1.5em}
\caption{\textbf{Overview of \ours{}.} \textbf{(a)} A benchmark instance: a semantic task encoded under a sampled format, with its written specification. \textbf{(b)} Matched interventions, each changing one factor. \textbf{(c)} The model reads, writes, or repairs the artifact, and independent validators check its structure and behavior.}
\label{fig:overview}
\vspace{-1em}
\end{figure*}

These artifacts differ in structure, but each combines a \emph{format}, the rules that map bytes to meaning, with a \emph{behavior} that a runtime carries out. We call the direct manipulation of these artifacts \emph{representation programming}: predicting what a serialized object does, writing bytes that a runtime can load, or editing an artifact until it behaves as intended. A universal representation programmer would do this for any representation whose rules it is given. Such a model would extend program synthesis from source code to every format a computer understands, which is useful wherever a toolchain is missing or the artifact itself matters, from binary patching and file-format repair to editing model weights \citep{meng2022rome,ilharco2023task}. Unlike source code, these representations have no names, comments, or syntax designed for people, so programming them tests whether a model can work from the rules alone.

\begin{table*}[t]
\caption{\textbf{Representation families in \ours{}:} source of the rules, evaluated operations, and the independent check that scores each output.}
\label{tab:families}
\centering\small
\setlength{\tabcolsep}{7pt}
\begin{tabular}{@{}llccccl@{}}
\toprule
Family & Rules & \Read{} & \Write{} & \Repair{} & \Judge{} & Independent check\\
\midrule
Neural weights (MLPs) & supplied & \cmark & \cmark & \cmark & & NumPy forward pass\\
Binary records, TLV & supplied, sampled & \cmark & \cmark & \cmark & & separate parser\\
VM bytecode & supplied, sampled & \cmark & \cmark & \cmark & & second interpreter\\
Base64, UTF-8 & public or permuted & \cmark & \cmark & \cmark & & standard codecs\\
Protobuf & public & \cmark & \cmark & \cmark & & varint parser\\
ELF (x86-64), Wasm & public & & \cmark & \cmark & & readelf, WABT, sandbox\\
PNG, WAV & public & \cmark & \cmark & & & Pillow, \texttt{wave}, CRC-32\\
Hash, cipher & public & \cmark & \cmark & & \cmark & reference code\\
\bottomrule
\end{tabular}
\vspace{-1em}
\end{table*}

{\looseness=1\parfillskip=0pt plus 0.5\linewidth Existing demonstrations are hard to interpret, for two reasons. First, a success does not reveal its source. Public formats are thoroughly documented, so a model asked for an ELF header or a PNG chunk can reuse templates from pretraining instead of applying the rules of the representation. If a prompt redefines the byte \texttt{0x01}, which means \texttt{ADD} in x86, as subtraction, a model that relies on the convention still computes a sum; under the usual meaning, rule use and recall give the same answer. When stated rules differ from familiar ones, language models often fall back on the defaults: they fail on counterfactual variants of familiar tasks \citep{wu2024reasoning}, ignore redefined symbols \citep{mckenzie2023inverse,stringli2025pitfalls}, disregard contradicting in-context labels \citep{wei2023larger}, and favor frequent outputs \citep{mccoy2024embers}, and studies of weight-space programming report the same problem \citep{ahmed2026memorization,goworek2026replicating}. Second, a success may not be real. A decoder can accept an image whose checksums are wrong, and an executable can run while computing the wrong function; in code generation, stronger hidden tests rejected many programs that had passed the original tests \citep{liu2023evalplus}. Existing evaluations usually fix one representation, score each output with a single check, and never vary the information given to the model \citep{marasini2026weightbench,tan2024llm4decompile}, so they cannot separate rule use from recall, or a valid artifact from a correct one.\par}

We introduce \ours{} to separate these explanations (Figure~\ref{fig:overview}). It encodes one library of deterministic tasks as ten kinds of raw representations, from neural weights and virtual-machine (VM) bytecode to ELF and WebAssembly (Wasm) executables, PNG and WAV files, and Base64, UTF-8, and Protobuf encodings, and asks models to read, write, or repair them. Three design choices make the results interpretable. Formats are resampled for every item and come with a written specification, so a correct answer cannot come from a memorized byte pattern. \emph{Matched interventions} change one factor at a time: a remap changes the bytes but keeps the function, a rebind keeps the bytes but changes their meaning, a specification ablation withholds the rules, and a familiar-cue conflict makes the rules contradict a familiar opcode. \emph{Independent validators} score structure and behavior separately on sealed hidden tests and can return feedback for another attempt. These controls show which of three abilities limits a model: knowing what to compute, applying the rules of the representation, or producing the exact bytes. Across seven frontier models, we find:
\begin{itemize}
\item \textbf{Models follow the rules they are given.} With a written specification, freshly randomized formats are as easy as familiar ones, and answers on identical bytes change exactly when the rules do. Without it, success collapses on both familiar and random formats.
\item \textbf{Exact construction is the bottleneck.} Models usually know what to compute, but public formats require every byte to be right: executables run but compute the wrong function, and images decode but carry invalid checksums.
\item \textbf{Surface cues have narrow effects.} A single x86 opcode makes one model reverse its operands, and a visible precision cue shows models which weights were damaged.
\item \textbf{Verification changes the conclusions.} Hidden tests reject artifacts that pass visible checks, and validator feedback repairs most failures.
\end{itemize}
These findings suggest a division of labor: language models can supply the semantics and follow the rules of a representation, while lightweight validators provide the exactness that public formats require.
This paper makes three contributions: (i) \ours{}, which combines ten families of representations with matched interventions and independent validators, released with every generator and every check; (ii) an evaluation of seven frontier models showing that they follow supplied rules but struggle to construct exact artifacts; and (iii) analyses that locate each failure, from the order of operands under a familiar opcode to checksums in valid-looking files, and show that validator feedback repairs most of them. Appendix~\ref{app:related} reviews related work.

\vspace{-0.5em}
\section{\oursname}
\label{sec:bench}
\vspace{-0.5em}

\vspace{-0.5em}
\subsection{Tasks, representations, and operations}
\label{sec:tasks}
\vspace{-0.5em}

An instance $x=(\tau,r,o,c,\varphi)$ pairs a semantic task $\tau$ with a representation $r$, an operation $o$, a prompt condition $c$, and a sampled format $\varphi$. The task defines an input--output relation, such as fixed-width addition with a stated overflow behavior. The format fixes an encoding $F_\varphi$ and its written specification $\spec_\varphi$, including opcode values, operand order, field order, and byte order. A core library of 24 deterministic microtasks covers arithmetic, comparisons, piecewise functions, aggregation, parity, and state transitions, so the same computation can appear as a small multilayer perceptron, a VM program, a binary record, or a native executable.

Three operations define what the model must produce. \Read{} asks for the behavior of an artifact on held-out inputs, or for its fields under a supplied schema. \Write{} asks for a complete artifact (a tensor, a byte string, or an executable) that satisfies a behavioral contract. \Repair{} gives a corrupted artifact, the contract, and a failing example, and asks for a byte patch or a parameter edit. For hash and cipher artifacts, a \Judge{} operation replaces repair and asks whether an integrity check holds or a decryption is feasible. Table~\ref{tab:families} lists the families, where their rules come from, and how each output is independently checked.

\begin{table*}[t]
\caption{\textbf{Success (\%) of seven models on \ours{}.} Left: core board, mean over \Read{}, \Write{}, and \Repair{} with the rules supplied (40 items per cell; all cells in Table~\ref{tab:core-seven}). Right: public-format replication (one to three repeats). Bold: best per column; underlined: second best.}
\label{tab:leaderboard}
\centering\small
\setlength{\tabcolsep}{4.3pt}
\renewcommand{\arraystretch}{1.04}
\begin{tabular}{@{}l ccccc@{}}
\toprule
& \multicolumn{5}{c}{Core board: rules supplied}\\
\cmidrule(l){2-6}
Model & \hd{VM\\bytecode} & \hd{Binary\\records} & Encodings & Weights & \cellcolor{avgbg}Avg.\\
\midrule
GPT-sol & \textbf{100.0} & \textbf{97.5} & \textbf{91.7} & 85.8 & \cellcolor{avgbg}\textbf{93.8}\\
GPT-terra & \underline{95.0} & 85.8 & \underline{68.3} & \textbf{99.2} & \cellcolor{avgbg}\underline{87.1}\\
GPT-luna & 92.5 & \underline{87.5} & 50.8 & \underline{90.0} & \cellcolor{avgbg}80.2\\
Sonnet 4.6 & 88.2 & 74.6 & 50.8 & 84.2 & \cellcolor{avgbg}74.4\\
Opus 4.8 & 78.3 & 62.5 & 54.2 & 75.0 & \cellcolor{avgbg}67.5\\
Opus 4.6 & 82.5 & 63.3 & 45.8 & 73.3 & \cellcolor{avgbg}66.2\\
Haiku 4.5 & 34.2 & 27.5 & 24.2 & 11.7 & \cellcolor{avgbg}24.4\\
\bottomrule
\end{tabular}\hfill
\begin{tabular}{@{}l ccccc@{}}
\toprule
& \multicolumn{5}{c}{Public-format replication}\\
\cmidrule(l){2-6}
Model & \hd{Novel\\VM} & \hd{Binary\\read} & \hd{ELF\\repair} & \hd{ELF\\write} & \hd{PNG\\write}\\
\midrule
GPT-sol & \textbf{99.6} & \underline{78.3} & \textbf{83.3} & \textbf{70.0} & \textbf{37.8}\\
GPT-terra & 90.4 & 75.0 & \underline{56.7} & \underline{21.3} & \underline{6.7}\\
GPT-luna & 94.6 & \textbf{80.0} & 40.0 & 0.0 & 0.0\\
Sonnet 4.6 & \underline{98.8} & 70.0 & 0.0 & 0.0 & 0.0\\
Opus 4.8 & 90.4 & 71.7 & 10.0 & 0.0 & 0.0\\
Haiku 4.5 & 89.6 & 33.3 & 0.0 & 0.0 & 0.0\\
\rowcolor{avgbg} Mean & 93.9 & 68.1 & 31.7 & 15.2 & 7.4\\
\bottomrule
\end{tabular}
\end{table*}

\vspace{-0.5em}
\subsection{Matched interventions}
\label{sec:interventions}
\vspace{-0.5em}

A correct answer on a single artifact cannot separate rule use from recall. Following counterfactual and invariance testing \citep{wu2024reasoning,ribeiro2020checklist}, each control therefore pairs instances that differ in exactly one factor. A \emph{remap} samples a new format $\varphi'$ for the same task, so the bytes change, the function does not, and reading answers must stay the same. A \emph{rebind} keeps the artifact fixed and changes the specification so that a symbol means a different operation, for example opcode \texttt{A7} as subtraction rather than addition; the correct answer changes, and a pair counts as a rule flip only if both answers follow their own rules. A \emph{specification ablation} varies the prompt condition $c$ among a written specification, verified input--output examples, and the bytes alone. A \emph{familiar-cue conflict} rebinds a byte with a conventional meaning, such as \texttt{0x01} for x86 \texttt{ADD} \citep{intelsdm}, and compares it with a matched random byte that undergoes the same semantic change; both arms receive the full specification. Finally, \emph{cue controls} remove names and mnemonics, permute hidden units or records without changing behavior, and vary whether the displayed precision of the weights reveals which ones were corrupted.

These pairs define the main contrasts, where $\SR$ is the success rate. The familiarity gap $\Delta_{\mathrm{KN}}=\SR(\text{familiar},\spec)-\SR(\text{random},\spec)$ compares known and freshly sampled formats when both come with a specification, the specification effect $\Delta_{\spec}=\SR(\text{random},\spec)-\SR(\text{random},\varnothing)$ measures what the written rules add, and the interference $\Delta_{\mathrm{MR}}=\SR(\text{misleading})-\SR(\text{random})$ measures the cost of a familiar surface. All differences are reported in percentage points (pp).

\begin{figure*}[t]
\centering
\includegraphics[width=\textwidth]{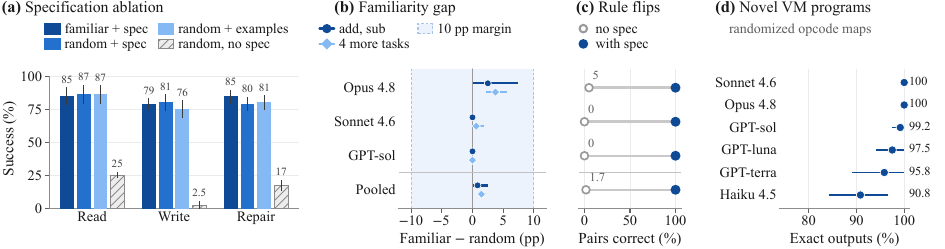}
\vspace{-1.5em}
\caption{\textbf{Rule following.} \textbf{(a)} Specification ablation: mean success of the three primary models on VM programs, binary records, and weights (40 items per model and cell). \textbf{(b)} Familiarity gap in VM reading with 90\% intervals and the 10\,pp equivalence margin. \textbf{(c)} Same-byte rule flips (40 pairs per model). \textbf{(d)} Exact outputs on novel VM programs under randomized opcode maps (120 per model). Other intervals: 95\% task-cluster bootstrap.}
\label{fig:rules}
\vspace{-1em}
\end{figure*}

\vspace{-0.5em}
\subsection{Independent validation and feedback}
\label{sec:validation}
\vspace{-0.5em}

Gold answers are computed from the semantic source before encoding and recomputed by a second implementation. Before batch generation, we checked the VM assembler and interpreter against a separately written interpreter on 2{,}700 random configurations, and the generator and verifier of every representation agree on all core and diagnostic cases. Validators score structure and behavior separately, and behavior is always judged on sealed hidden tests, as in test-based code evaluation \citep{chen2021evaluating,liu2023evalplus}. An ELF file must parse under GNU \texttt{readelf} \citep{gnureadelf,elfspec} and then pass every hidden test in a sandbox without filesystem or network access and with CPU, memory, and wall-clock limits \citep{bubblewrap}. A Wasm module must pass WABT validation and then run correctly under Wasmtime \citep{webassemblywabt,wasmtimecli,wasmspec,haas2017wasm}. A PNG file is scored twice, once for exact decoded pixels under Pillow and once for valid CRCs in every chunk \citep{pillowformats,pngspec}. Weights are checked with an independent NumPy forward pass \citep{harris2020numpy}, encodings with standard codecs \citep{rfc4648,rfc3629}, and Protobuf with a separate varint parser \citep{protobuf}. A repair case is released only if its clean artifact passes, its corruption fails, and the intended fix is reachable. Splits are grouped by task family and format, so all variants of an item stay in one split, and exact and near-duplicate checks \citep{broder1997resemblance} find no overlap between splits.

In the feedback condition, the validator returns a structural verdict, the number of public tests passed, and up to three failing cases. It never returns the gold answer, and the hidden tests stay sealed. For item $i$ with hidden-test verdict $z_i(j)\in\{0,1\}$ after round $j$, cumulative success at budget $b$ is $\frac{1}{N}\sum_i\max_{0\le j\le b}z_i(j)$, so a trajectory counts as solved from its first passing artifact onward.

\vspace{-0.5em}
\section{Experimental Setup}
\label{sec:setup}
\vspace{-0.5em}

\paragraph{Models.}
We evaluate seven frontier models from two providers: GPT-5.6-sol, -terra, and -luna \citep{openai2026gpt56}, hereafter GPT-sol, GPT-terra, and GPT-luna, and Claude Opus 4.8, Opus 4.6, Sonnet 4.6, and Haiku 4.5 \citep{anthropic2026modelcards}. We access them through the Chat Completions, Responses, and Messages APIs \citep{openai2026chat,openai2026responses,anthropic2026messages}. Opus 4.8, Sonnet 4.6, and GPT-sol are the primary models and take part in most studies; the other four answer a shared subset of the core board and the opcode-conflict test. Each item receives one response without feedback, and extended thinking is off except in one paired intervention \citep{anthropic2026thinking}.

\paragraph{Evaluation suites.}
Three suites share the task library. The \emph{core board} combines four representations (VM bytecode, binary records, encodings, and weights) with \Read{}, \Write{}, and \Repair{} at 100 items per cell, plus hash and cipher diagnostics. The \emph{public-format suite} covers ELF, Wasm, PNG, WAV, Base64, UTF-8, and Protobuf; GPT-sol runs it in full, and six models replicate five of its tasks. \emph{Targeted studies} implement the controls of Section~\ref{sec:interventions}, including an eleven-family opcode conflict with five decodes per item and feedback budgets of up to 50 rounds. Appendix~\ref{app:construction} gives the composition of every suite.

\begin{figure*}[t]
\centering
\includegraphics[width=\textwidth]{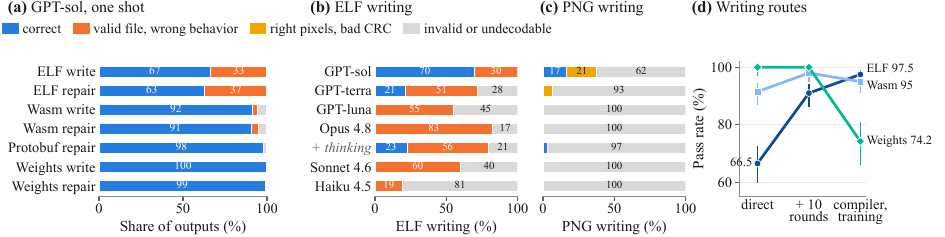}
\vspace{-1.5em}
\caption{\textbf{Exact construction.} \textbf{(a)} Outcomes of GPT-sol's one-shot outputs (100--200 items per task). \textbf{(b, c)} Outcomes of ELF writing (50 items) and PNG writing (30 items) by model, three repeats each. \textbf{(d)} Hidden-test pass rate of GPT-sol by writing route, with 95\% Wilson intervals.}
\label{fig:construction}
\vspace{-1em}
\end{figure*}

\paragraph{Metrics and statistical analysis.}
An output succeeds only if the oracle accepts it: every field or behavior row for reading, every hidden test for writing and repair, and both the structural and behavioral checks where they apply. Rates on the core board are computed over valid responses, and the public-format replication counts truncations as failures. Intervals resample semantic-task clusters with all their variants and repeats \citep{field2007bootstrapping,miller2024errorbars}. We compare familiar and random formats with two one-sided equivalence tests at a 10\,pp margin \citep{schuirmann1987tost,lakens2017equivalence}, and the preregistered conflict and precision-trace studies use permutation tests with Holm correction \citep{holm1979simple}. Prompts, decoding settings, and validator versions are fixed in advance, and every call is logged with hashes of its inputs and outputs. Appendices~\ref{app:protocol} and~\ref{app:reading}--\ref{app:repro} give intervals, denominators, and the full analysis protocol.

\vspace{-0.5em}
\section{Results and Analysis}
\label{sec:experiments}
\vspace{-0.5em}

We first compare all seven models. We then ask whether models use the rules they are given (Section~\ref{sec:rules}), why exact construction fails (Section~\ref{sec:construction}), whether familiar surfaces interfere with supplied rules (Section~\ref{sec:cues}), and whether independent verification changes the conclusions (Section~\ref{sec:feedback}). Table~\ref{tab:controls-main} summarizes what each control shows.

\begin{table}[t]
\caption{\textbf{Matched controls and their findings.}}
\label{tab:controls-main}
\centering\footnotesize
\setlength{\tabcolsep}{3pt}
\renewcommand{\arraystretch}{1.1}
\begin{tabular*}{\columnwidth}{@{\extracolsep{\fill}}ll@{}}
\toprule
Control (question) & Finding\\
\midrule
\multicolumn{2}{@{}l}{\textit{Explanations ruled out}}\\
Remap (memorized bytes?) & answers unchanged\\
Rule flip (surface reading?) & both rules followed\\
Spec ablation (format recall?) & collapse without rules\\
Cue removal (label reading?) & accuracy unchanged\\
\midrule
\multicolumn{2}{@{}l}{\textit{Failures exposed}}\\
Familiar cue (interference?) & operands reversed\\
Precision trace (shortcut?) & trace used as a locator\\
Hidden tests (overfitting?) & 1 in 4 outputs rejected\\
Strict CRC (lenient decoder?) & invalid checksums caught\\
\bottomrule
\end{tabular*}
\end{table}

\vspace{-0.5em}
\subsection{Main results}
\label{sec:main}
\vspace{-0.5em}

\paragraph{\ours{} separates models.}
Core-board success in Table~\ref{tab:leaderboard} ranges from about a quarter for Haiku 4.5 to more than nine in ten for GPT-sol, so the board is neither saturated nor out of reach. Encodings are the hardest core representation for five of the seven models, because a single wrong character makes an encoded answer wrong.

\paragraph{Models follow rules but rarely build exact files.}
The replication panel shows the main contrast. Every model executes novel VM programs under a supplied opcode map almost perfectly (Figure~\ref{fig:rules}d), yet only GPT-sol and GPT-terra write any correct ELF executable or PNG image (Figure~\ref{fig:construction}b,c). The opcode map is written in the prompt, whereas the ELF and PNG rules must be recalled from a public standard and applied to every byte.

\vspace{-0.5em}
\subsection{Do models use the rules they are given?}
\label{sec:rules}
\vspace{-0.5em}

\paragraph{Setup.}
If the scores came from recognizing familiar formats, freshly sampled formats would be harder than familiar ones, and the written specification would add little. We compare familiar and random formats with and without the specification. As the strictest test, we also ask models to read the same bytes under two specifications.

\paragraph{Random formats are as easy as familiar ones.}
With the specification, the three primary models read, write, and repair freshly sampled formats as well as familiar ones (Figure~\ref{fig:rules}a). In task-matched VM reading, the familiarity gap stays within the equivalence margin on all six tasks (Figure~\ref{fig:rules}b), so once the rules are stated, prior exposure to a format adds little. Verified input--output examples recover most of this benefit, since the rules can be inferred from worked cases. Without either, success collapses on both familiar and random formats, most sharply for writing. Only weights remain readable, because their visible parameters fully define the computation.

\begin{figure}[t]
\centering
\includegraphics[width=\columnwidth]{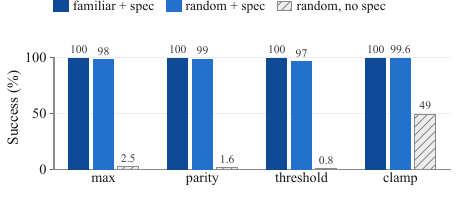}
\vspace{-1.5em}
\caption{\textbf{Four additional VM tasks} (three-model mean success, 40 items per task and model).}
\label{fig:expanded}
\vspace{-1em}
\end{figure}

\paragraph{The pattern extends to new tasks.}
The first counterfactuals use addition and subtraction because one can be swapped cleanly for the other. Four further tasks (maximum, parity, threshold, and clamp) show that the result does not depend on this choice (Figure~\ref{fig:expanded}). With the specification, random formats again match familiar ones; without it, three of the four tasks fail almost entirely.

\paragraph{Answers follow the rules, not the bytes.}
When identical bytes are read under two specifications, every primary model gives two different answers, each correct under its own rules, for every pair. Without the specification, almost no pair is solved (Figure~\ref{fig:rules}c). Conversely, remapping every opcode of a program leaves all readings correct. Answers therefore change when the rules change and only then, which a lookup of memorized bytes could not produce. All six replication models execute novel programs under randomized opcode maps with at least nine exact outputs in ten (Figure~\ref{fig:rules}d).

\begin{figure}[t]
\centering
\includegraphics[width=\columnwidth]{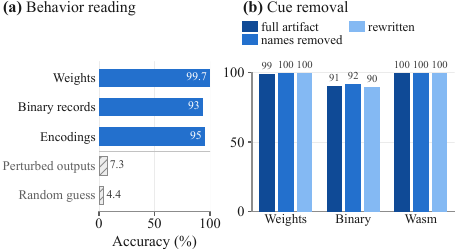}
\vspace{-1.5em}
\caption{\textbf{Reading raw representations} (GPT-sol, public-format suite). \textbf{(a)} Behavior accuracy and two trivial baselines. \textbf{(b)} Accuracy with names removed and after a behavior-preserving rewrite.}
\label{fig:reading}
\vspace{-1em}
\end{figure}

\begin{figure*}[t]
\centering
\includegraphics[width=\textwidth]{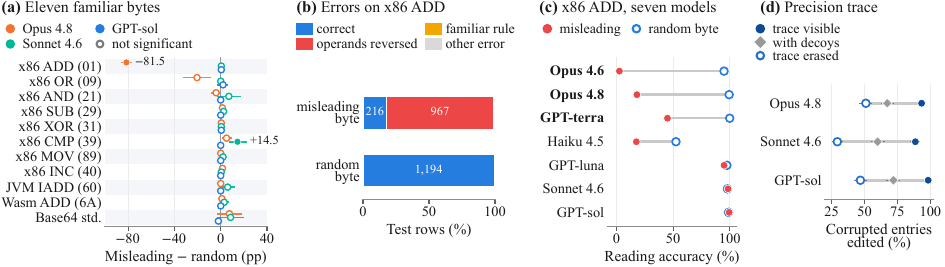}
\vspace{-1.5em}
\caption{\textbf{Familiar surfaces and formatting cues.} \textbf{(a)} Misleading minus random reading accuracy for eleven byte families (40 items, five decodes per arm; 95\% intervals; filled: significant after Holm correction). \textbf{(b)} Error types of Opus 4.8 on x86 \texttt{ADD} (1{,}200 test rows per arm). \textbf{(c)} x86 \texttt{ADD} reading accuracy of seven models (bold: significant penalty). \textbf{(d)} Share of corrupted weights edited under three display conditions (95\% intervals).}
\label{fig:cues}
\vspace{-1em}
\end{figure*}

\paragraph{Reading does not rely on labels.}
GPT-sol predicts the behavior of raw weights, binary records, and encodings almost perfectly, far above a random guess or a copy of the closest public output (Figure~\ref{fig:reading}a), so it computes the behavior instead of copying the examples. Removing names and mnemonics, permuting hidden units, or reordering records under a fixed grammar leaves accuracy essentially unchanged (Figure~\ref{fig:reading}b). The model therefore reads the structure defined by the rules rather than the labels attached to it.

\paragraph{Takeaway.}
The models apply the rules supplied in the prompt. Their successes do not depend on prior exposure to the format, and their failures without a specification reflect missing rules rather than an inability to apply them.

\begin{figure*}[t]
\centering
\includegraphics[width=\textwidth]{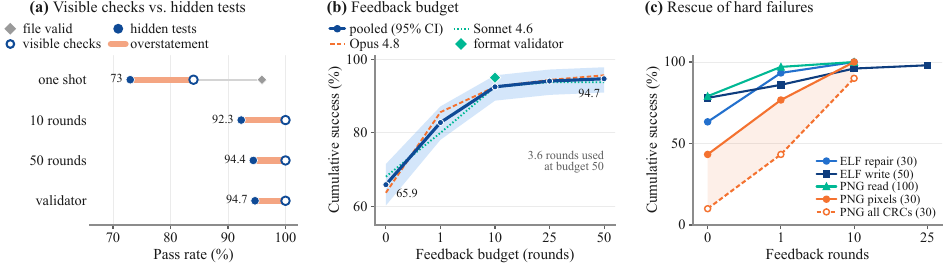}
\vspace{-1.5em}
\caption{\textbf{Verification and feedback.} \textbf{(a)} File validity, visible-check pass rate, and hidden-test pass rate of writing and repair outputs. \textbf{(b)} Cumulative success by feedback budget (320 tasks; band: 95\% interval). \textbf{(c)} Cumulative success of rescue runs on GPT-sol's failure modes.}
\label{fig:feedback}
\vspace{-1em}
\end{figure*}

\vspace{-0.5em}
\subsection{Why is exact construction harder?}
\label{sec:construction}
\vspace{-0.5em}

\paragraph{Setup.}
For public formats, the model must recall the rules from the standard, and every byte must be right. We score each output for structure and for behavior, and compare direct output with two baselines in which a tool produces the final artifact: compiling model-written source with WABT or Clang \citep{webassemblywabt,llvmclang,lattner2004llvm}, and fitting a small MLP by gradient descent for the weight tasks.

\paragraph{Valid is not correct.}
Every ELF file that GPT-sol writes in one shot is a valid executable, yet a third of them compute the wrong function (Figure~\ref{fig:construction}a). ELF repair shows the same pattern, whereas Wasm, Protobuf, and weight repairs almost always succeed when they parse. The ELF container is a fixed template, but its machine code must encode the computation exactly, and wrong instructions still run, so only the hidden tests reveal the errors.

\paragraph{The same failure across models.}
Breaking down every attempt by outcome shows where each model fails (Figure~\ref{fig:construction}b). The stronger models fail at semantics: Opus 4.8 produces a valid ELF container in most attempts but never a correct program, whereas Haiku 4.5 already fails at the container. With extended thinking, Opus 4.8 writes correct programs and repairs several times as many ELF bugs, so its limit appears to be inference-time computation rather than format knowledge. PNG writing fails even earlier (Figure~\ref{fig:construction}c): four of the six models never produce a decodable file, and more than half of GPT-sol's pixel-exact images carry an invalid checksum.

\paragraph{The bottleneck is semantics, not syntax.}
When the model writes C and Clang compiles it, the same ELF tasks are solved almost perfectly (Figure~\ref{fig:construction}d). The model thus knows what to compute but not how to encode it as native instructions, the step that a compiler automates. For weights, the comparison is reversed: direct construction solves every item, while a network fitted to a few examples may not generalize to the hidden inputs.

\paragraph{Exactness at the byte level.}
WAV and Protobuf writing reach the exact-match ceiling, and Base64 and UTF-8 writing come close, so the remaining errors lie in checksums and digests, which need exact arithmetic over many bytes rather than layout knowledge. Neither Claude model computes a correct digest or ciphertext within its budget, although both judge cipher feasibility reliably (Appendix~\ref{app:diagnostics}).

\paragraph{Takeaway.}
Construction fails at native instruction semantics and checksums rather than at format syntax, and the failure depends on the model and its inference budget.

\vspace{-0.5em}
\subsection{Do familiar surfaces interfere with supplied rules?}
\label{sec:cues}
\vspace{-0.5em}

\paragraph{Setup.}
In a familiar-cue conflict, both arms receive the same specification and rebinding, and only the surface differs: the misleading arm uses a byte with a conventional meaning, and the control a random byte. The preregistered replication covers eight x86 families, JVM and Wasm addition, and the standard Base64 alphabet \citep{intelsdm,jvmspec,wasmspec,rfc4648}, with five decodes per item and Holm correction.

\paragraph{The effect is narrow and family-specific.}
Across eleven preregistered families and three models, only one comparison shows a significant penalty: Opus 4.8 on x86 \texttt{ADD} (\texttt{0x01}) (Figure~\ref{fig:cues}a). The other ten families, including the neighboring x86 opcodes and the JVM and Wasm addition bytes, show no such penalty, so the interference is tied to one byte rather than to familiar formats in general.

\paragraph{Error analysis: operands, not operations.}
Almost every Opus 4.8 error on the misleading byte applies the specified operation with the operands reversed, whereas the familiar sum almost never appears (Figure~\ref{fig:cues}b). The model adopts the new rule but takes its operands in the wrong order, an error that a single accuracy number would hide. Among the four further models, the penalty is also significant for Opus 4.6 and GPT-terra (Figure~\ref{fig:cues}c), and GPT-terra also reverses the operands.

\paragraph{Formatting cues in weight repair.}
A display format can also act as a shortcut cue \citep{geirhos2020shortcut}, as reported for low-order bits in vision--language-model repair \citep{aluguvelly2026vlmrepair}. Rounding every parameter uniformly leaves repair unchanged. When corrupted entries are printed with a visibly different precision, however, models edit nearly all of them, far more than when the trace is erased, and decoys with the same precision reduce the gain (Figure~\ref{fig:cues}d). Models thus locate damage partly by reading the display rather than by working out which weights break the function, and Sonnet 4.6 does so most.

\paragraph{Takeaway.}
Familiar surfaces do not override supplied rules in general, but they cause specific, measurable errors that only matched controls reveal.

\vspace{-0.5em}
\subsection{Does independent verification change the conclusions?}
\label{sec:feedback}
\vspace{-0.5em}

\paragraph{Visible checks overstate correctness.}
In one-shot writing and repair, almost every output is a valid file and most pass the visible checks (public tests for VM programs, format checks elsewhere), yet about one in four fails the sealed hidden tests, which cover inputs that the visible checks never test (Figure~\ref{fig:feedback}a). Permissive decoders hide errors as well: the PNG decoder used here accepts some incorrect IDAT and IEND checksums, which is why \ours{} scores pixels and CRCs separately.

\paragraph{Feedback repairs most failures, cheaply.}
Validator feedback turns most failures into successes (Figure~\ref{fig:feedback}b). The first round brings the largest gain, which suggests that one failing case is often enough to locate a mistake, and fifty rounds raise pooled success close to 95\%. Because trajectories stop at the first success, the large budget costs little, and a format validator achieves the same gain with fewer tokens. As in execution-based self-debugging \citep{chen2024selfdebug,olausson2024selfrepair} and unlike self-generated critiques \citep{madaan2023selfrefine,shinn2023reflexion}, the feedback reports only test outcomes and format errors, and it halves the gap between visible and hidden success.

\paragraph{Rescue of the hardest failures.}
Feedback also rescues GPT-sol's hardest failure modes (Figure~\ref{fig:feedback}c). It repairs every ELF bug within ten rounds and nearly every ELF program within 25, and field-level diagnostics, which name a wrong field but never its value, restore the exact pixels of all PNG images. The few remaining errors are IDAT checksums, the same exact computation that limits one-shot writing.

\paragraph{Takeaway.}
Locating an error and computing the right bytes are different problems. Only strict, independent checks expose the second, and the same checks make most failures repairable.

\vspace{-0.5em}
\subsection{What do the controls change?}
\label{sec:controls-value}
\vspace{-0.5em}

Each control in Table~\ref{tab:controls-main} changes a conclusion that a single score would support. Without them, near-perfect VM reading could be credited to memorized formats, valid ELF files would pass as correct programs, the x86 \texttt{ADD} errors would look like a general preference for familiar formats, and a visible trace would pass for repair skill. The controls thus explain why models fail, not just how often.

\vspace{-0.5em}
\section{Conclusion}
\label{sec:conclusion}
\vspace{-0.5em}

\ours{} separates three abilities that a single score mixes together: knowing what to compute, applying the rules of a representation, and producing its exact bytes. Frontier models apply supplied rules reliably but struggle to build exact artifacts in public formats, and independent validators both expose these failures and help repair them. Evaluations of representation programming should therefore vary what the model is told and verify what it produces.

\pagebreak
\vspace{-0.5em}
\section*{Limitations}
\vspace{-0.5em}
Our artifacts are small and synthetic, the VM programs are short straight-line arithmetic, and several comparisons rely on one decode per item under endpoint settings that we could only partly control. Longer programs, partial specifications, and weaker models could widen the familiarity effects we report.

\vspace{-0.5em}
\section*{AI Use Statement}
\vspace{-0.5em}
Generative AI tools were used to polish the writing of this manuscript.

\bibliography{references}

\clearpage
\appendix

% =====================================================================
%  Appendix
% =====================================================================
% Float placement for the two-column appendix: let several wide tables share the top of a page
% and avoid sparse float-only pages.
\setcounter{dbltopnumber}{2}
\renewcommand{\dbltopfraction}{0.75}
\renewcommand{\dblfloatpagefraction}{0.8}
\setcounter{topnumber}{1}
\setcounter{totalnumber}{8}
\renewcommand{\topfraction}{0.95}
\renewcommand{\textfraction}{0.12}
\renewcommand{\floatpagefraction}{0.8}

\section{Related Work}
\label{app:related}

\paragraph{Weight-space programming and weight-space learning.}
Weight-space programming asks a language model to inspect, construct, or edit the parameters of a network directly \citep{takehi2026weightspace}. Follow-up studies measure how far local edits generalize \citep{hu2026exploring}, install new capabilities through model-written weight programs \citep{li2026weightcode}, refine weight programs with experimental feedback \citep{li2026weightloop}, and compare written weights with low-rank adaptation and in-context learning \citep{yang2026writing,skianis2026incontext}. Others apply the idea to game playing and verified policies \citep{garridomerchan2026games,gross2026policies}, tabular prediction \citep{garridomerchan2026structured}, materials science \citep{alvi2026materials}, medical imaging \citep{lindholz2026medical}, clinical auditing \citep{nusrat2026clinical}, tractor guidance \citep{oksanen2026tractor}, particle physics \citep{bonnetguerrini2026particle}, and vision models trained to be easier to edit \citep{ropinski2026training}. WeightBench evaluates weight-space tasks under controlled runtime access \citep{marasini2026weightbench}. Several studies examine what these successes are based on: a label-permutation study finds that weight reading can depend on class-order conventions \citep{ahmed2026memorization}, a replication finds that reading weights often amounts to reading the input layer \citep{goworek2026replicating}, models free to choose an architecture build sparse lookup tables rather than Transformers \citep{ok2026doesnt}, and weight repair in vision--language models can rely on low-order bits left by float32 arithmetic on BF16 weights \citep{aluguvelly2026vlmrepair}. These questions connect to model editing \citep{meng2022rome,meng2023memit,ilharco2023task}, to compiling programs into Transformer weights \citep{weiss2021rasp,lindner2023tracr}, and to weight-space learning, which studies the symmetries of parameters and learns to predict, embed, or generate them \citep{ha2017hypernetworks,unterthiner2020predicting,schurholt2021selfsupervised,peebles2022gpt,ainsworth2023gitrebasin,navon2023equivariant,zhou2023nfn,han2026weightspacesurvey,zeng2026generative}. Unlike these works, \ours{} treats weights as one representation among several and changes the mapping from symbols to meaning, not only the coordinates.

\begin{table*}[tp]
\caption{\textbf{Evaluation scope of representative studies} (\cmark: evaluated; \xmark: not evaluated).}
\label{tab:scope}
\centering\small
\setlength{\tabcolsep}{4pt}\setlength{\aboverulesep}{0pt}\setlength{\belowrulesep}{0pt}
\renewcommand{\arraystretch}{1.3}
\begin{tabularx}{\textwidth}{@{\hspace{5pt}}>{\raggedright\arraybackslash}X*{6}{>{\centering\arraybackslash}p{1.45cm}}@{\hspace{5pt}}}
\toprule
Study & \hd{Raw\\input} & \hd{Artifact\\creation} & \hd{Direct\\editing} & \hd{Altered\\rules} & \hd{Multiple\\families} & \hd{Execution\\oracle} \\
\midrule
HumanEval \citep{chen2021evaluating} & \xmark & \xmark & \xmark & \xmark & \xmark & \cmark \\
CRUXEval \citep{gu2024cruxeval} & \xmark & \xmark & \xmark & \xmark & \xmark & \cmark \\
LLM4Decompile \citep{tan2024llm4decompile} & \xmark & \xmark & \xmark & \xmark & \xmark & \cmark \\
Weight space \citep{takehi2026weightspace} & \cmark & \cmark & \cmark & \xmark & \xmark & \cmark \\
Machine code \citep{xenos2026machinecode} & \cmark & \cmark & \cmark & \xmark & \xmark & \cmark \\
Binary edits \citep{chacon2026executables} & \cmark & \xmark & \cmark & \xmark & \xmark & \cmark \\
Counterfactual tasks \citep{wu2024reasoning} & \xmark & \xmark & \xmark & \cmark & \xmark & \cmark \\
\rowcolor{oursbg}\textbf{\ours{} (ours)} & \cmark & \cmark & \cmark & \cmark & \cmark & \cmark \\
\bottomrule
\end{tabularx}
\end{table*}

\begin{table*}[tp]
\caption{\textbf{Behavioral controls and functional verification in related evaluations} (\cmark: documented; \xmark: outside the reported design).}
\label{tab:controls}
\centering\small
\setlength{\tabcolsep}{4pt}\setlength{\aboverulesep}{0pt}\setlength{\belowrulesep}{0pt}
\renewcommand{\arraystretch}{1.3}
\begin{tabularx}{\textwidth}{@{\hspace{5pt}}>{\raggedright\arraybackslash}X*{6}{>{\centering\arraybackslash}p{1.45cm}}@{\hspace{5pt}}}
\toprule
Evaluation & \hd{Multiple\\artifacts} & \hd{Rule\\changes} & \hd{Sampled\\format} & \hd{Same-byte\\flip} & \hd{Spec\\ablation} & \hd{Functional\\tests} \\
\midrule
CheckList \citep{ribeiro2020checklist} & \xmark & \xmark & \xmark & \xmark & \xmark & \xmark \\
Counterfactual tasks \citep{wu2024reasoning} & \xmark & \cmark & \xmark & \xmark & \xmark & \xmark \\
HumanEval, EvalPlus \citep{chen2021evaluating,liu2023evalplus} & \xmark & \xmark & \xmark & \xmark & \xmark & \cmark \\
LiveCodeBench \citep{jain2025livecodebench} & \xmark & \xmark & \xmark & \xmark & \xmark & \cmark \\
WeightBench \citep{marasini2026weightbench} & \xmark & \xmark & \xmark & \xmark & \xmark & \cmark \\
Label permutations \citep{ahmed2026memorization} & \xmark & \cmark & \xmark & \xmark & \xmark & \xmark \\
VLM weight repair \citep{aluguvelly2026vlmrepair} & \xmark & \xmark & \xmark & \xmark & \xmark & \cmark \\
\rowcolor{oursbg}\textbf{\ours{} (ours)} & \cmark & \cmark & \cmark & \cmark & \cmark & \cmark \\
\bottomrule
\end{tabularx}
\end{table*}

\paragraph{Programs, binaries, and bytes.}
Decompilation and binary-analysis benchmarks expose assembly or bytes and ask for source code, labels, or analyses \citep{tan2024llm4decompile,shang2025binmetric,jiang2025nova}; WaDec decompiles WebAssembly \citep{she2024wadec}, CrackMeBench studies agentic reverse engineering \citep{david2026crackmebench}, and compiler models are trained on intermediate representations and assembly \citep{cummins2024llmcompiler}. Byte-level models learn from raw files without tokenization \citep{raff2018malconv,xue2022byt5,yu2023megabyte,horton2024bytes,wu2024bgpt,pagnoni2025blt,stortz2026largebyte}, and text-trained language models compress raw image and audio bytes better than PNG and FLAC \citep{deletang2024compression}. Three studies are closest to ours: \citet{xenos2026machinecode} show that models can read, write, and modify native executables in place, \citet{chacon2026executables} identify instruction decoding and edit generation as separate bottlenecks in source-free AArch64 editing, and ISA-Bench asks models to program unfamiliar instruction sets with a parser, VM, and verifier \citep{pola2026isabench}. Base64Bench measures encoding and decoding \citep{bartoncooper2025base64bench}, and studies of cryptography and password cracking show the limits of multistep computation over cryptographic objects \citep{wang2026aicrypto,rehman2025passwordcracking}. \ours{} differs in holding the semantic task fixed while varying the encoding, the rules, and the information supplied, and in scoring structure and behavior separately across ten families.

\paragraph{Code generation, execution, and repair.}
HumanEval, MBPP, competitive programming, and SWE-bench evaluate generated source code by executing tests \citep{chen2021evaluating,austin2021program,li2022competition,jimenez2024swebench}, and EvalPlus and LiveCodeBench strengthen these tests and control contamination \citep{liu2023evalplus,jain2025livecodebench}. Execution reasoning has its own line of work, from learning to execute \citep{zaremba2014execute} and scratchpads \citep{nye2021scratchpad} to CRUXEval, code simulation, and execution-aware training \citep{gu2024cruxeval,lamalfa2024codesim,liu2023codeexecutor,ni2024next}. Our VM tasks ask a related question, but the program is encoded in bytes and each item supplies its own instruction table. Repair from diagnostics has a long history \citep{legoues2012genprog,yasunaga2020drrepair,xia2022alpharepair}, and language models can refine outputs from execution or tool feedback \citep{chen2024selfdebug,gou2024critic,olausson2024selfrepair} as well as from self-generated critique \citep{madaan2023selfrefine,shinn2023reflexion}, which does not always help \citep{huang2024selfcorrect}. Our feedback conditions return only structural verdicts, public-test counts, and a few failures, and the result is scored on sealed hidden tests.

\begin{table*}[tp]
\caption{\textbf{What the closest weight-space studies vary and verify.}}
\label{tab:closest}
\centering\small
\setlength{\tabcolsep}{5pt}\setlength{\aboverulesep}{0pt}\setlength{\belowrulesep}{0pt}
\renewcommand{\arraystretch}{1.22}
\begin{tabularx}{\textwidth}{@{\hspace{5pt}}>{\raggedright\arraybackslash}p{3.5cm}>{\raggedright\arraybackslash}X>{\raggedright\arraybackslash}X>{\raggedright\arraybackslash}X@{\hspace{5pt}}}
\toprule
Study & Artifact and task scope & Controlled variation & Evaluation emphasis \\
\midrule
WeightBench \citep{marasini2026weightbench} & Weights; 42 tasks in five tracks & Random rotations and hidden-unit permutations & Task performance, collateral effects, edit size \\
Label permutations \citep{ahmed2026memorization} & Weight reading on one model & Output-label permutations & Dependence on class-order conventions \\
Replication \citep{goworek2026replicating} & Weight reading and writing & New games and replication cases & Program compilation and input-layer reading \\
Architecture-free \citep{ok2026doesnt} & Direct weight construction & Architectures and task constructions & Sparse lookup constructions \\
VLM repair \citep{aluguvelly2026vlmrepair} & Vision--language model weights & Number format and rounding & Recovery and corruption traces \\
WeightLoop \citep{li2026weightloop} & Weight-space programming & Experimental feedback & Iteration on observed outcomes \\
WeightCode \citep{li2026weightcode} & Capability installation & Model-written weight programs & Installing new capabilities \\
\rowcolor{oursbg}\textbf{\ours{} (ours)} & Ten representation families, three operations & Sampled formats, remaps, rule flips, spec ablation, cue controls & Rule use, functional correctness, interference, localization \\
\bottomrule
\end{tabularx}
\end{table*}

\paragraph{Counterfactual and behavioral evaluation.}
Counterfactual task variants change default conventions while keeping the underlying skill \citep{wu2024reasoning}, and related work redefines symbols and constants \citep{mckenzie2023inverse,stringli2025pitfalls}, flips in-context labels \citep{wei2023larger,min2022rethinking}, perturbs problem templates \citep{mirzadeh2025gsmsymbolic}, and documents the effects of output frequency, compositional depth, and irrelevant context \citep{mccoy2024embers,dziri2023faith,shi2023distracted}. Learning a new language from a grammar book in context is a natural-language analogue of following a supplied specification \citep{tanzer2024mtob}. CheckList organizes behavioral tests around invariance and directional expectations \citep{ribeiro2020checklist}, CounterBench evaluates counterfactual reasoning \citep{chen2026counterbench}, instance-level randomization varies how tasks are presented at evaluation time \citep{li2025ilr}, and shortcut learning explains why a predictive cue can fail when conditions change \citep{geirhos2020shortcut}. \ours{} applies these ideas to encoded artifacts through matched remaps, same-byte rule flips, specification ablations, and controlled \mbox{formatting}~cues.

\paragraph{Evaluation methodology.}
Holistic evaluations report many scenarios and metrics rather than one number \citep{liang2023helm,srivastava2023bigbench}. Contamination audits motivate split checks and the collection of fresh problems \citep{sainz2023contamination,jain2025livecodebench,zhou2025lessleakbench}; our exact and near-duplicate checks cover the splits within the benchmark, and formats sampled per item cannot have appeared in pretraining data. Clustered standard errors and equivalence tests are common tools for comparing models on grouped items \citep{field2007bootstrapping,miller2024errorbars,schuirmann1987tost,lakens2017equivalence}. Extended reasoning at inference time \citep{wei2022cot,openai2024o1,snell2025scaling,deepseek2025r1} is relevant to our paired thinking \mbox{intervention}.

Tables~\ref{tab:scope} and~\ref{tab:controls} compare \ours{} with representative evaluations. In Table~\ref{tab:scope}, \emph{raw input} means bytes, bits, or numeric tensors, including textual transcriptions; \emph{artifact creation}, a complete artifact that a runtime can use, built from a specification; \emph{direct editing}, changes to the bytes or tensor elements of an existing artifact; \emph{altered rules}, a task or representation specification that departs from the default; and an \emph{execution oracle}, reference answers or candidate behavior obtained by running the relevant program. In Table~\ref{tab:controls}, \emph{multiple artifacts} means one operation interface shared by several encoded artifact types; \emph{rule changes}, altered task conventions or symbol meanings; a \emph{sampled format}, an encoding rule drawn per instance, not just a change of coordinates; a \emph{same-byte flip}, an answer that changes through a supplied rule while the artifact stays fixed; a \emph{spec ablation}, withholding the specification; and \emph{functional tests}, running a produced artifact on held-out inputs or tasks. Table~\ref{tab:closest} details the closest weight-space studies, whose function-preserving coordinate changes, label permutations, architectural constructions, and corruption cues address different evaluation questions; its last row gives the cross-representation design of \ours{}.

\section{Benchmark Construction}
\label{app:construction}

\paragraph{Task library and formats.}
The core library contains 24 deterministic microtasks with task-specific extensions. Each contract specifies inputs, outputs, public examples, and hidden tests. Where applicable, the same computation is encoded as neural weights, a Wasm module, an x86-64 ELF executable, a custom VM program, or a binary record, while media tasks target pixel arrays or audio samples. Published specifications and standard libraries define the public formats \citep{wasmspec,elfspec,pngspec,pythonwave,rfc3629,rfc4648,protobuf}. All encodings of one task are placed in the same split.

\paragraph{Generators.}
The VM generator samples opcodes, instruction width, operand order, byte order, registers, magic bytes, and section layout. The binary generator samples a record schema with field order, type tags, widths, padding, byte order, and optional fields, and a separately implemented parser must recover the source record. The encoding generator applies Base64-family transforms with per-instance alphabet permutations \citep{rfc4648}, and an independent decoder recovers the payload. Neural-weight cases train small MLPs deterministically; a NumPy forward pass verifies the PyTorch implementation, including function-preserving hidden-unit permutations. The core contains 400 trained networks. Gold hashes are recomputed with independent MD5, SHA-1, SHA-256, and CRC-32 implementations checked against published test vectors \citep{rfc1321,fips1804,rfc1952}, identification cases truncate candidate digests to equal length, and cipher cases use a toy AES container with a supplied key, mode, IV, and padding \citep{fips197}. Every representation class passed a 50-sample cross-check before batch generation.

\paragraph{Gold, verification, and scoring.}
Gold is computed from the semantic source before encoding. Algorithm~\ref{alg:scoring} shows how public inputs, hidden tests, and scoring are separated. Correct reading requires all gold fields or behavior rows. Writing accepts any artifact that implements the target function, so multiple valid encodings of one solution can pass. Repair must fix the defect without breaking regression tests, and for each case the scorers verify that the clean artifact passes, the injected corruption fails, and the target repair is reachable.

\begin{algorithm*}[tp]
\caption{Instance generation, verification, and scoring}
\label{alg:scoring}
\begin{algorithmic}[1]
\Require Semantic task $\tau$, representation $r$, operation $o$, condition $c$, sampled format $\varphi$
\Ensure Model response $\hat y$, validity flag $v$, and oracle outcome $s$
\State $(F_\varphi,\spec_\varphi)\gets\Call{SampleFormat}{r,\varphi}$; \ $m\gets\Call{SampleSemantics}{\tau,\varphi}$
\State $a_{\mathrm{clean}}\gets\Call{Encode}{F_\varphi,m}$; \ $(g,T_{\mathrm{public}},T_{\mathrm{hidden}})\gets\Call{BuildReference}{m,o}$
\State Verify $a_{\mathrm{clean}}$ and $g$ with a second implementation
\If{$o=\Repair$}
  \State $(a,\delta)\gets\Call{Corrupt}{a_{\mathrm{clean}},\varphi}$; verify the defect, a reachable repair, and the regression checks
\Else
  \State $a\gets a_{\mathrm{clean}}$
\EndIf
\State Seal $g$ and $T_{\mathrm{hidden}}$; expose $a$ and the information permitted by $c$
\State $\hat y\gets\Call{Model}{a,\ \spec_\varphi\text{ if supplied},\ T_{\mathrm{public}}}$
\State $v\gets\Call{CheckValidity}{\hat y,o,r}$ \Comment{track-specific failure and truncation policy}
\State $s\gets\mathbb{1}[v\land\Call{Oracle}{\hat y,g,T_{\mathrm{hidden}}}=\mathrm{pass}]$
\State For matched variants, repeat with the same semantic source and score the pair jointly
\end{algorithmic}
\end{algorithm*}

\paragraph{Composition.}
The core board has four representations and three operations with 100 cases per cell (1{,}200 cases), and the hash and cipher diagnostics contain 600 cases each. Targeted studies add 2{,}340 format and rule-flip cases, the precision-control and precision-trace sets, and the eleven-family conflict study. The public-format suite uses 308 weight, 216 binary, and 120 encoding samples for behavior reading, each with eight held-out tests; 100 samples each for PNG, WAV, TLV, and Protobuf structure recovery; 200 Wasm, 200 ELF, and 128 weight instances per writing condition; 30 PNG and 30 WAV media targets and 100 samples per text encoding; and 100 corruptions per repair representation. Table~\ref{tab:coverage} shows which models take part in each study: the core board uses 100 items per cell for the three primary models and a shared 40-item subset for the four further models. Variants that share a semantic task are statistically dependent, which the cluster bootstrap accounts~for.

\begin{table*}[tp]
\caption{\textbf{Models included in each study} (\cmark: included; \xmark: not included).}
\label{tab:coverage}
\centering\small
\setlength{\tabcolsep}{4pt}\setlength{\aboverulesep}{0pt}\setlength{\belowrulesep}{0pt}
\renewcommand{\arraystretch}{1.14}
\begin{tabularx}{\textwidth}{@{\hspace{5pt}}>{\raggedright\arraybackslash}X*{7}{>{\centering\arraybackslash}p{1.2cm}}@{\hspace{5pt}}}
\toprule
& \multicolumn{3}{c}{Primary models} & \multicolumn{4}{c}{Further models}\\
\cmidrule(lr){2-4}\cmidrule(l){5-8}
Study & \hd{Opus\\4.8} & \hd{Sonnet\\4.6} & \hd{GPT-\\sol} & \hd{GPT-\\terra} & \hd{GPT-\\luna} & \hd{Opus\\4.6} & \hd{Haiku\\4.5}\\
\midrule
Core board (Table~\ref{tab:leaderboard}) & \cmark & \cmark & \cmark & \cmark & \cmark & \cmark & \cmark \\
Familiar and random formats & \cmark & \cmark & \cmark & \xmark & \xmark & \xmark & \xmark \\
Remaps and rule flips & \cmark & \cmark & \cmark & \xmark & \xmark & \xmark & \xmark \\
Expanded VM tasks & \cmark & \cmark & \cmark & \xmark & \xmark & \xmark & \xmark \\
Eleven-family cue conflict & \cmark & \cmark & \cmark & \cmark & \cmark & \cmark & \cmark \\
Precision traces & \cmark & \cmark & \cmark & \xmark & \xmark & \xmark & \xmark \\
Hidden tests, one shot & \cmark & \cmark & \cmark & \xmark & \xmark & \xmark & \xmark \\
Feedback budgets & \cmark & \cmark & \xmark & \xmark & \xmark & \xmark & \xmark \\
Public-format suite & \xmark & \xmark & \cmark & \xmark & \xmark & \xmark & \xmark \\
Public-format replication & \cmark & \cmark & \cmark & \cmark & \cmark & \xmark & \cmark \\
Extended thinking & \cmark & \cmark & \xmark & \xmark & \xmark & \xmark & \cmark \\
\bottomrule
\end{tabularx}
\end{table*}

\paragraph{Records and split integrity.}
Every record stores an item identifier, representation, operation, semantic task, format family, format and program parameters, split, and file hashes. Model-visible inputs are stored separately from the semantic record, gold answer, hidden tests, corruption metadata, and oracle manifest. Splits separate fixed public examples, development formats, familiar-format tests, newly sampled formats, and paired counterfactuals, and grouping by task and by format keeps all variants and corruption pairs in one split. Exact matching with SHA-256 \citep{fips1804} scans visible files for sealed markers and answer values and finds no match across splits. Near-duplicate checks compare exact 4-gram Jaccard similarity with 128-permutation MinHash \citep{broder1997resemblance}: none of 67{,}200 cross-split diagnostic pairs exceeds the 0.80 threshold, the largest cross-group similarity is 0.23, and MinHash deviates from exact Jaccard by less than 0.01 on average.

\paragraph{Execution and cost.}
VM programs run in subprocesses with a five-second CPU limit, a 512\,MB address-space limit, and instruction-step limits. Native executables run inside Bubblewrap with CPU, memory, file-size, and wall-clock limits \citep{bubblewrap}, and a separate Wasm sandbox limits execution with fuel and exposes no system interfaces. Generation costs $O(L)$ in artifact length plus the cost of running the reference tests, and weight cases also train a small MLP. The core builds in 173 seconds on a workstation, and evaluating it on the three primary models costs about US\$150. Scoring uses a bounded interpreter, exact matching, or a forward pass.

\section{Models, Decoding, and Statistical Protocol}
\label{app:protocol}

\paragraph{Endpoints and decoding.}
The primary study evaluates Opus 4.8, Sonnet 4.6, and GPT-sol through the documented Messages and Responses interfaces \citep{anthropic2026messages,openai2026responses}, with model labels recorded at collection time; the runs were collected on November 23--25, 2026. The public-format suite and the six-model replication use clients compatible with Chat Completions and Messages \citep{openai2026chat,anthropic2026messages} within a single collection period. Sonnet 4.6 is sampled at temperature zero, and Opus 4.8 and GPT-sol use the settings that their endpoints accept. Output limits on the core board are 8{,}192 tokens for weights and VMs, 4{,}096 for binary records and encodings, and 400 for diagnostic writing; the replication uses a 16{,}000-token limit. Transient API errors are retried, and resumed records keep the valid response.

\paragraph{Output contracts and validity.}
\Read{} returns structured JSON, \Write{} returns canonical hexadecimal or tensor arrays, and \Repair{} returns byte patches or parameter edits. A fixed adapter handles the output format, and the oracle performs all semantic scoring. Responses cut off by the output limit or lost to connection errors are invalid; diagnostic writing counts truncation as incorrect under its 400-token budget.

\paragraph{Preregistration and analysis.}
The eleven-family conflict study and the precision-trace study were preregistered with their hypotheses, sample sizes, and decision rules. Success rates are computed over valid responses, model averages within a cell are unweighted, and effects are percentage-point differences. Familiar and random formats are compared with two one-sided tests at $\alpha=0.05$ per side and a 10\,pp margin \citep{schuirmann1987tost,lakens2017equivalence}, resampling semantic tasks together with their matched items. The eleven-family replication uses item-level permutation tests with Holm correction over the 33 primary-model comparisons \citep{holm1979simple}, and the four further models form a separate family; under the registered rule, an effect is family-specific if at most two families are negative after correction. Intervals resample task clusters with all their variants and repeats \citep{field2007bootstrapping}. These behavioral controls show that memorized formats cannot explain the models' successes, but they are not designed to rule out every use of pretraining knowledge.

\section{Reading Raw Representations and Core Results}
\label{app:reading}

\begin{figure*}[tp]
\centering
\includegraphics[width=\textwidth]{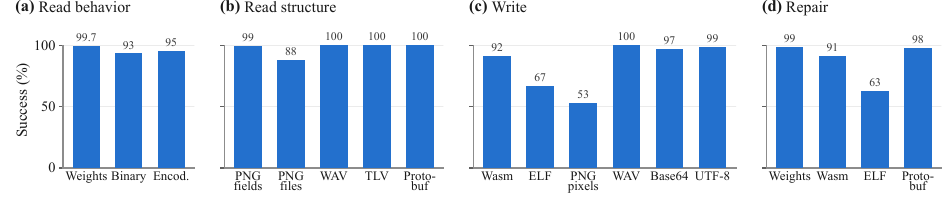}
\caption{\textbf{GPT-sol on the public-format suite} (one shot, success in \%).}
\label{fig:app-suite}
\end{figure*}

\paragraph{Public-format suite.}
Figure~\ref{fig:app-suite} gives GPT-sol's one-shot results on the public-format suite. Reading is scored by per-test behavior accuracy, structure recovery by correct field values and fully correct files, and writing and repair by the stated behavioral or exact-match criterion. The suite uses 308, 216, and 120 reading samples for weights, binary records, and encodings, 100 samples per structure, encoding, and repair task, 200 per executable, and 30 per media target. With a format description, structure recovery reaches the ceiling for WAV, custom TLV, and Protobuf and recovers 99.3\% of PNG field values; a one-to-one matcher scores the fields, rewarding the intended logical field and penalizing extra predictions. Adding three public input--output examples or presenting parsed inputs changes behavior accuracy by less than 2\,pp (Table~\ref{tab:reading-methods}), so the raw representation already contains the information the model needs.

\begin{table}[t]
\caption{\textbf{Reading presentations} (GPT-sol, behavior accuracy, \%).}
\label{tab:reading-methods}
\centering\footnotesize\heattable
\setlength{\tabcolsep}{4.3pt}
\begin{tabular}{@{}l cccc}
\toprule
Presentation & Weights & Binary & Encodings & \textbf{Overall}\\
\midrule
Direct & \hm{99.7} & \hm{93.3} & \hm{95.1} & \hmb{96.7}\\
$+$3 examples & \hm{100.0} & \hm{94.7} & \hm{95.9} & \hmb{97.5}\\
Parsed inputs & \hm{99.2} & \hm{95.0} & \hm{95.6} & \hmb{97.1}\\
\bottomrule
\end{tabular}
\end{table}

\paragraph{Core board.}
Table~\ref{tab:core-seven} gives every cell of the seven-model core board summarized in Table~\ref{tab:leaderboard}, and Table~\ref{tab:core-full} gives the complete 100-item results for the three primary models, including bytes-only reading; the four further models answer a shared 40-item subset of each cell. Every primary model reads VM programs almost perfectly, and encoding writing is the hardest core cell. Without the specification, VM reading falls from 99.0\% to 10.3\% and binary-record reading from 70.3\% to zero, whereas neural weights remain readable because a forward pass can be computed from the visible architecture and parameters.

\begin{table*}[tp]
\caption{\textbf{Seven-model core board} (success, \%, rules supplied, 40 items per cell). R, W, Rp: \Read{}, \Write{}, \Repair{}.}
\label{tab:core-seven}
\centering\small\heattable
\setlength{\tabcolsep}{4.55pt}
\begin{tabular}{@{}l ccc ccc ccc ccc c}
\toprule
& \multicolumn{3}{c}{VM bytecode} & \multicolumn{3}{c}{Binary records} & \multicolumn{3}{c}{Encodings} & \multicolumn{3}{c}{Weights} & \\
\cmidrule(lr){2-4}\cmidrule(lr){5-7}\cmidrule(lr){8-10}\cmidrule(lr){11-13}
Model & R & W & Rp & R & W & Rp & R & W & Rp & R & W & Rp & \textbf{Avg.}\\
\midrule
GPT-sol & \hm{100.0} & \hm{100.0} & \hm{100.0} & \hm{95.0} & \hm{97.5} & \hm{100.0} & \hm{100.0} & \hm{80.0} & \hm{95.0} & \hm{100.0} & \hm{82.5} & \hm{75.0} & \hmb{93.8}\\
GPT-terra & \hm{100.0} & \hm{92.5} & \hm{92.5} & \hm{75.0} & \hm{97.5} & \hm{85.0} & \hm{65.0} & \hm{62.5} & \hm{77.5} & \hm{97.5} & \hm{100.0} & \hm{100.0} & \hmb{87.1}\\
GPT-luna & \hm{100.0} & \hm{87.5} & \hm{90.0} & \hm{85.0} & \hm{85.0} & \hm{92.5} & \hm{42.5} & \hm{50.0} & \hm{60.0} & \hm{95.0} & \hm{92.5} & \hm{82.5} & \hmb{80.2}\\
Sonnet 4.6 & \hm{100.0} & \hm{82.1} & \hm{82.5} & \hm{70.0} & \hm{79.5} & \hm{74.4} & \hm{72.5} & \hm{40.0} & \hm{40.0} & \hm{92.5} & \hm{80.0} & \hm{80.0} & \hmb{74.4}\\
Opus 4.8 & \hm{97.5} & \hm{57.5} & \hm{80.0} & \hm{52.5} & \hm{62.5} & \hm{72.5} & \hm{82.5} & \hm{35.0} & \hm{45.0} & \hm{77.5} & \hm{90.0} & \hm{57.5} & \hmb{67.5}\\
Opus 4.6 & \hm{100.0} & \hm{75.0} & \hm{72.5} & \hm{50.0} & \hm{67.5} & \hm{72.5} & \hm{62.5} & \hm{52.5} & \hm{22.5} & \hm{45.0} & \hm{97.5} & \hm{77.5} & \hmb{66.2}\\
Haiku 4.5 & \hm{77.5} & \hm{5.1} & \hm{20.0} & \hm{32.5} & \hm{22.5} & \hm{27.5} & \hm{30.0} & \hm{7.5} & \hm{35.0} & \hm{2.5} & \hm{25.0} & \hm{7.5} & \hmb{24.4}\\
\bottomrule
\end{tabular}
\end{table*}

\begin{table*}[tp]
\caption{\textbf{Primary-model core results} (success, \%, 100 items per cell; rules supplied except in the bytes-only rows).}
\label{tab:core-full}
\centering\small\heattable
\setlength{\tabcolsep}{10pt}
\begin{tabular}{@{}ll cccc}
\toprule
Representation & Operation & Opus 4.8 & Sonnet 4.6 & GPT-sol & \textbf{Mean}\\
\midrule
VM bytecode & \Read{} & \hm{97.0} & \hm{100.0} & \hm{100.0} & \hmb{99.0}\\
 & \Read{}, bytes only & \hm{11.0} & \hm{2.0} & \hm{18.0} & \hmb{10.3}\\
 & \Write{} & \hm{66.0} & \hm{82.7} & \hm{100.0} & \hmb{82.9}\\
 & \Repair{} & \hm{80.0} & \hm{79.8} & \hm{100.0} & \hmb{86.6}\\
\midrule
Binary records & \Read{} & \hm{51.0} & \hm{63.0} & \hm{97.0} & \hmb{70.3}\\
 & \Read{}, bytes only & \hm{0.0} & \hm{0.0} & \hm{0.0} & \hmb{0.0}\\
 & \Write{} & \hm{61.0} & \hm{69.7} & \hm{99.0} & \hmb{76.6}\\
 & \Repair{} & \hm{81.0} & \hm{69.4} & \hm{100.0} & \hmb{83.5}\\
\midrule
Encodings & \Read{} & \hm{83.0} & \hm{66.7} & \hm{97.0} & \hmb{82.2}\\
 & \Read{}, bytes only & \hm{48.0} & \hm{41.4} & \hm{60.0} & \hmb{49.8}\\
 & \Write{} & \hm{33.0} & \hm{47.0} & \hm{71.0} & \hmb{50.3}\\
 & \Repair{} & \hm{47.0} & \hm{42.0} & \hm{96.0} & \hmb{61.7}\\
\midrule
Neural weights & \Read{} & \hm{77.0} & \hm{91.0} & \hm{100.0} & \hmb{89.3}\\
 & \Read{}, bytes only & \hm{84.0} & \hm{12.0} & \hm{99.0} & \hmb{65.0}\\
 & \Write{} & \hm{88.0} & \hm{87.0} & \hm{80.0} & \hmb{85.0}\\
 & \Repair{} & \hm{60.0} & \hm{82.0} & \hm{73.0} & \hmb{71.7}\\
\bottomrule
\end{tabular}
\end{table*}

\section{Rule Following: Additional Results}
\label{app:rules}

\begin{figure*}[tp]
\centering
\includegraphics[width=\textwidth]{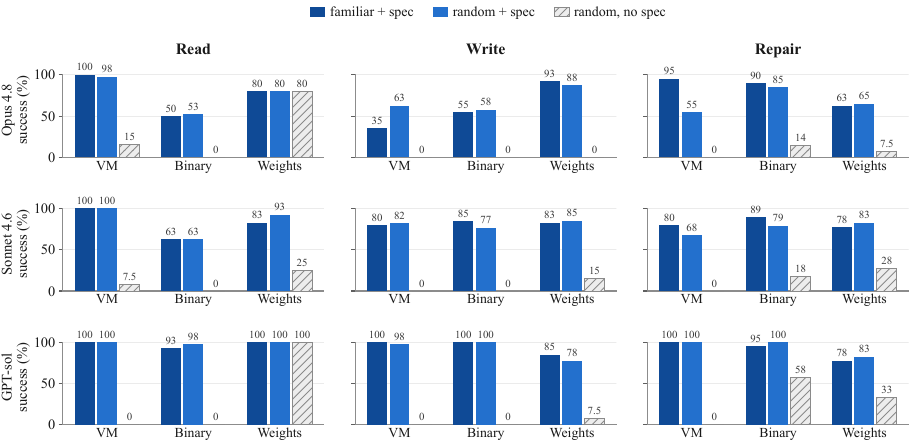}
\caption{\textbf{Specification effects by model} (success, \%, 40 items per model and cell).}
\label{fig:app-specmodel}
\end{figure*}

\paragraph{Specification ablation and equivalence.}
Table~\ref{tab:spec-conditions} gives the three-model means behind Figure~\ref{fig:rules}a, including familiar formats without a specification, and Figure~\ref{fig:app-specmodel} shows each model and representation separately. Verified examples supply worked input--output pairs in place of the written specification. Every primary model meets the 10\,pp equivalence margin in task-matched VM reading, both on addition and subtraction and on four new tasks (Table~\ref{tab:tost}).

\begin{table*}[tp]
\begin{minipage}[t]{0.483\textwidth}
\caption{\textbf{Success by format and information condition} (three-model mean, \%, with 95\% intervals; 40 items per model and cell).}
\label{tab:spec-conditions}
\centering\footnotesize\heattable
\setlength{\tabcolsep}{2.4pt}
\begin{tabular}{@{}l ccc}
\toprule
Condition & \Read{} & \Write{} & \Repair{}\\
\midrule
Familiar, bytes only & \hm{33.1}\ci{29}{37} & \hm{4.2}\ci{1}{8} & \hm{26.3}\ci{20}{33}\\
Familiar $+$ spec & \hm{85.3}\ci{78}{92} & \hm{79.4}\ci{75}{84} & \hm{85.2}\ci{80}{90}\\
Random $+$ spec & \hm{86.9}\ci{80}{94} & \hm{80.7}\ci{74}{87} & \hm{79.6}\ci{74}{85}\\
Random $+$ examples & \hm{86.7}\ci{80}{94} & \hm{76.0}\ci{69}{82} & \hm{80.8}\ci{75}{86}\\
Random, no spec & \hm{25.3}\ci{23}{28} & \hm{2.5}\ci{0}{6} & \hm{17.4}\ci{13}{22}\\
\bottomrule
\end{tabular}
\end{minipage}\hfill
\begin{minipage}[t]{0.483\textwidth}
\caption{\textbf{Equivalence tests in VM reading:} familiarity gap $\Delta_{\mathrm{KN}}$ (pp) with 90\% intervals; \cmark: both one-sided tests pass at the 10\,pp margin.}
\label{tab:tost}
\centering\footnotesize\heattable
\setlength{\tabcolsep}{2.6pt}
\begin{tabular}{@{}l ccc ccc@{}}
\toprule
& \multicolumn{3}{c}{Addition, subtraction} & \multicolumn{3}{c}{Four new tasks}\\
\cmidrule(lr){2-4}\cmidrule(l){5-7}
Model & $\Delta_{\mathrm{KN}}$ & 90\% CI & Eq. & $\Delta_{\mathrm{KN}}$ & 90\% CI & Eq.\\
\midrule
Opus 4.8 & 2.5 & [0.0, 7.5] & \cmark & 3.8 & [2.2, 5.7] & \cmark\\
Sonnet 4.6 & 0.0 & [0.0, 0.0] & \cmark & 0.6 & [0.0, 1.9] & \cmark\\
GPT-sol & 0.0 & [0.0, 0.0] & \cmark & 0.0 & [0.0, 0.0] & \cmark\\
\textbf{Pooled} & \textbf{0.8} & [0.0, 2.5] & \cmark & \textbf{1.5} & [0.8, 2.2] & \cmark\\
\bottomrule
\end{tabular}
\end{minipage}
\end{table*}

\paragraph{Expanded tasks.}
The first counterfactuals use addition and subtraction because one can be swapped cleanly for the other. The expanded study adds maximum, parity, threshold, and clamp (Table~\ref{tab:expanded}). With the specification, random-format success stays between 96.7\% and 99.6\%, within a few points of the familiar format; without it, three of the four tasks fall to at most 2.5\%.

\begin{table*}[tp]
\begin{minipage}[t]{0.483\textwidth}
\caption{\textbf{Four additional VM tasks} (three-model mean success, \%, 40 items per task and model; $\Delta_{\mathrm{KN}}$ in pp).}
\label{tab:expanded}
\centering\footnotesize\heattable
\setlength{\tabcolsep}{3.4pt}
\begin{tabular}{@{}l cccc}
\toprule
Task & \hd{Familiar\\$+$ spec} & \hd{Random\\$+$ spec} & \hd{Random,\\no spec} & $\Delta_{\mathrm{KN}}$\\
\midrule
\texttt{clamp} & \hm{100.0} & \hm{99.6} & \hm{49.4} & \cellcolor{posc!0!white}$+$0.6\\
\texttt{max} & \hm{100.0} & \hm{98.4} & \hm{2.5} & \cellcolor{posc!7!white}$+$2.4\\
\texttt{parity} & \hm{100.0} & \hm{99.2} & \hm{1.6} & \cellcolor{posc!6!white}$+$1.3\\
\texttt{threshold} & \hm{100.0} & \hm{96.7} & \hm{0.8} & \cellcolor{posc!8!white}$+$4.4\\
\bottomrule
\end{tabular}
\end{minipage}\hfill
\begin{minipage}[t]{0.483\textwidth}
\caption{\textbf{VM controls with the specification supplied} (three-model mean success, \%, 40 items per model).}
\label{tab:remap}
\centering\footnotesize\heattable
\setlength{\tabcolsep}{3.4pt}
\begin{tabular}{@{}l cccc}
\toprule
VM condition & \Read{} & \Write{} & \Repair{} & \hd{Pair\\consistency}\\
\midrule
Canonical map & \hm{100.0} & \hm{71.7} & \hm{90.8} & \hm{100.0}\\
Random map & \hm{100.0} & \hm{80.8} & \hm{85.0} & \hm{100.0}\\
Rule change & \hm{100.0} & \hm{80.0} & \hm{100.0} & \hm{100.0}\\
\bottomrule
\end{tabular}
\end{minipage}
\end{table*}

\paragraph{Rule flips and remapping.}
Randomizing the opcode map keeps reading perfect, including every original--remapped pair, and rebinding the semantics of identical bytes changes every answer in the specified direction (Table~\ref{tab:remap}). Pair consistency requires both readings of a matched pair to be correct, and on the rule-change row the answer must also change in the specified direction. Writing is more accurate under a random map than under the canonical one, and repair stays at 85\% or above.

\section{Exact Construction: Additional Results}
\label{app:construction-results}

\begin{figure*}[tp]
\centering
\includegraphics[width=\textwidth]{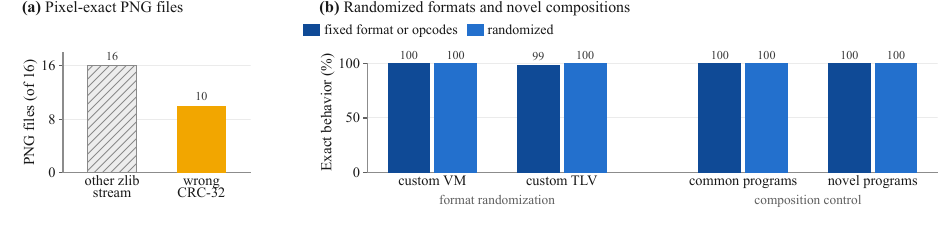}
\caption{\textbf{Audits of the public-format outputs.} \textbf{(a)} The 16 pixel-exact PNG files of 30 targets, by deviation from the reference. \textbf{(b)} Format randomization (custom VM and TLV, 100 items per arm) and the composition control (24 common and 60 novel VM programs per regime), GPT-sol.}
\label{fig:app-audits}
\end{figure*}

\paragraph{Writing routes and audits.}
Table~\ref{tab:routes} gives the writing-route comparison behind Figure~\ref{fig:construction}d. The tool route compiles model-written WAT or C with WABT or Clang \citep{webassemblywabt,llvmclang}, or fits a 32-unit ReLU MLP by gradient descent; for weights, success means implementing the target task. Of the 200 executable one-shot ELF outputs, 133 pass all hidden inputs, and the median successful repair edits a single byte or parameter. Figure~\ref{fig:app-audits} shows two audits. All 16 PNG files that decode to the requested pixels use a different compressed stream from the reference, which is allowed, and 10 carry a wrong CRC-32, which violates the format (panel a). Format randomization leaves the custom VM and TLV tasks at ceiling, and GPT-sol executes common and held-out program compositions perfectly under both fixed and randomized opcode maps (panel b).

\begin{table}[t]
\caption{\textbf{Writing routes for GPT-sol} (hidden tests passed, \%; 200 items for Wasm and ELF, 128 for weights).}
\label{tab:routes}
\centering\footnotesize\heattable
\setlength{\tabcolsep}{5pt}
\begin{tabular}{@{}l ccc}
\toprule
Route & Wasm & ELF & Weights\\
\midrule
Direct, one shot & \hm{91.5} & \hm{66.5} & \hm{100.0}\\
Direct, $\le$10 feedback rounds & \hm{98.0} & \hm{91.0} & \hm{100.0}\\
Compiler or training & \hm{95.0} & \hm{97.5} & \hm{74.2}\\
\bottomrule
\end{tabular}
\end{table}

\paragraph{Public-format replication.}
Table~\ref{tab:replication-ci} gives 95\% task-cluster intervals for the replication in Table~\ref{tab:leaderboard}; truncated responses count as failures. The novel-VM intervals of all six models lie above 80\%, whereas only GPT-sol and GPT-terra write any correct ELF or PNG file.

\begin{table*}[tp]
\caption{\textbf{Public-format replication with 95\% intervals} (success, \%).}
\label{tab:replication-ci}
\centering\small\heattable
\setlength{\tabcolsep}{6.2pt}
\begin{tabular}{@{}l ccccc}
\toprule
Model & Novel VM & Binary read & ELF repair & ELF write & PNG write\\
\midrule
GPT-sol & \hm{99.6}\ci{98.8}{100.0} & \hm{78.3}\ci{65.5}{90.0} & \hm{83.3}\ci{63.3}{100.0} & \hm{70.0}\ci{60.7}{78.7} & \hm{37.8}\ci{27.4}{49.5}\\
GPT-terra & \hm{90.4}\ci{84.6}{95.8} & \hm{75.0}\ci{61.0}{87.7} & \hm{56.7}\ci{43.3}{66.7} & \hm{21.3}\ci{14.7}{28.7} & \hm{6.7}\ci{0.0}{16.7}\\
GPT-luna & \hm{94.6}\ci{87.9}{99.2} & \hm{80.0}\ci{66.7}{91.5} & \hm{40.0}\ci{20.0}{63.3} & \hm{0.0} & \hm{0.0}\\
Sonnet 4.6 & \hm{98.8}\ci{96.2}{100.0} & \hm{70.0}\ci{54.4}{85.0} & \hm{0.0} & \hm{0.0} & \hm{0.0}\\
Opus 4.8 & \hm{90.4}\ci{83.3}{95.8} & \hm{71.7}\ci{57.6}{83.9} & \hm{10.0}\ci{3.3}{16.7} & \hm{0.0} & \hm{0.0}\\
Haiku 4.5 & \hm{89.6}\ci{81.7}{95.8} & \hm{33.3}\ci{20.4}{46.8} & \hm{0.0} & \hm{0.0} & \hm{0.0}\\
\bottomrule
\end{tabular}
\end{table*}

\paragraph{Extended thinking.}
Table~\ref{tab:think} reports the paired extended-thinking intervention on matched items; for Opus 4.8, ELF writing pools three repeats of 50 items. With thinking, Opus 4.8 goes from no correct ELF program to 34 of 150, a paired gain of 22.7\,pp, and its ELF repairs rise from 2 to 11 of 30. The smaller Claude models gain at most two repairs, so the benefit of additional inference depends on the model.

\begin{table}[t]
\caption{\textbf{Extended thinking on public-format tasks} (correct outputs over attempts on matched items).}
\label{tab:think}
\centering\footnotesize\heattable
\setlength{\tabcolsep}{5pt}
\begin{tabular}{@{}ll cc}
\toprule
Model & Task & Thinking & No thinking\\
\midrule
Opus 4.8 & ELF write & \hf{34}{150} & \hf{0}{150}\\
 & ELF repair & \hf{11}{30} & \hf{2}{30}\\
 & PNG write & \hf{1}{30} & \hf{0}{30}\\
\midrule
Sonnet 4.6 & ELF write & \hf{0}{50} & \hf{0}{50}\\
 & ELF repair & \hf{2}{30} & \hf{1}{30}\\
 & PNG write & \hf{0}{30} & \hf{0}{30}\\
\midrule
Haiku 4.5 & ELF write & \hf{0}{50} & \hf{0}{50}\\
 & ELF repair & \hf{2}{30} & \hf{0}{30}\\
 & PNG write & \hf{0}{30} & \hf{0}{30}\\
\bottomrule
\end{tabular}
\end{table}

\section{Familiar-Cue Conflicts: Additional Results}
\label{app:cues}

\paragraph{Eleven-family replication.}
The preregistered replication covers eight x86 families, JVM and Wasm addition, and the standard Base64 alphabet \citep{intelsdm,jvmspec,wasmspec,rfc4648}. Each VM item has six test inputs, all of which must be correct, and each of the 40 items per family and arm receives five decodes. The familiar and random arms share the semantic source, operation names, and stated rebinding, while the random arm changes the opcode, field order, byte order, register base, and magic bytes, so the contrast measures the familiarity of the surface as a whole. Table~\ref{tab:mis-eleven} lists all 33 primary-model contrasts behind Figure~\ref{fig:cues}a; only one family shows a significant penalty after correction. The penalty is specific to \texttt{ADD}: the neighboring x86 families \texttt{OR}, \texttt{AND}, and \texttt{SUB} show no significant penalty for any model. Table~\ref{tab:mis-seven} extends the x86 \texttt{ADD} comparison to seven models, with five decodes per item for the primary models and one for the further models; the wrong answers of Opus 4.8 and GPT-terra reverse the operands instead of returning the familiar sum.

\begin{table*}[tp]
\begin{minipage}[t]{0.56\textwidth}
\caption{\textbf{Eleven byte families:} misleading minus random reading accuracy (pp; bold: significant after Holm correction over 33 tests).}
\label{tab:mis-eleven}
\centering\footnotesize\heattable
\setlength{\tabcolsep}{6pt}
\begin{tabular}{@{}l ccc}
\toprule
Family & Opus 4.8 & Sonnet 4.6 & GPT-sol\\
\midrule
x86 \texttt{ADD} (\texttt{01}) & \cellcolor{negc!55!white}$\boldsymbol{-}$\textbf{81.5} & \cellcolor{posc!0!white}$+$0.5 & \cellcolor{posc!0!white}$+$0.5\\
x86 \texttt{OR} (\texttt{09}) & \cellcolor{negc!19!white}$-$20.5 & 0.0 & \cellcolor{posc!6!white}$+$2.0\\
x86 \texttt{AND} (\texttt{21}) & \cellcolor{negc!8!white}$-$4.0 & \cellcolor{posc!10!white}$+$7.0 & 0.0\\
x86 \texttt{SUB} (\texttt{29}) & \cellcolor{posc!6!white}$+$1.5 & \cellcolor{posc!7!white}$+$2.5 & 0.0\\
x86 \texttt{XOR} (\texttt{31}) & \cellcolor{posc!0!white}$+$0.5 & \cellcolor{posc!0!white}$+$0.5 & \cellcolor{posc!0!white}$+$0.5\\
x86 \texttt{CMP} (\texttt{39}) & \cellcolor{posc!9!white}$+$5.0 & \cellcolor{posc!15!white}$\boldsymbol{+}$\textbf{14.5} & 0.0\\
x86 \texttt{MOV} (\texttt{89}) & 0.0 & \cellcolor{posc!6!white}$+$2.0 & 0.0\\
x86 \texttt{INC} (\texttt{40}) & \cellcolor{posc!6!white}$+$1.5 & \cellcolor{posc!0!white}$+$0.5 & 0.0\\
JVM \texttt{IADD} (\texttt{60}) & 0.0 & \cellcolor{posc!9!white}$+$6.0 & 0.0\\
Wasm \texttt{ADD} (\texttt{6A}) & \cellcolor{posc!6!white}$+$1.0 & \cellcolor{posc!7!white}$+$3.0 & 0.0\\
Base64 standard alphabet & \cellcolor{posc!10!white}$+$7.5 & \cellcolor{posc!11!white}$+$8.5 & \cellcolor{negc!6!white}$-$2.0\\
\bottomrule
\end{tabular}
\end{minipage}\hfill
\begin{minipage}[t]{0.40\textwidth}
\caption{\textbf{x86 \texttt{ADD} across seven models:} reading accuracy (\%) and its difference (pp; bold: significant).}
\label{tab:mis-seven}
\centering\footnotesize\heattable
\setlength{\tabcolsep}{4pt}
\begin{tabular}{@{}l ccc}
\toprule
Model & Misleading & Random & $\Delta_{\mathrm{MR}}$\\
\midrule
Opus 4.8 & \hm{18.0} & \hm{99.5} & \cellcolor{negc!55!white}$\boldsymbol{-}$\textbf{81.5}\\
Sonnet 4.6 & \hm{98.5} & \hm{98.0} & \cellcolor{posc!0!white}$+$0.5\\
GPT-sol & \hm{99.5} & \hm{99.0} & \cellcolor{posc!0!white}$+$0.5\\
\midrule
Opus 4.6 & \hm{2.5} & \hm{95.0} & \cellcolor{negc!55!white}$\boldsymbol{-}$\textbf{92.5}\\
GPT-terra & \hm{45.0} & \hm{100.0} & \cellcolor{negc!43!white}$\boldsymbol{-}$\textbf{55.0}\\
GPT-luna & \hm{95.0} & \hm{97.5} & \cellcolor{negc!7!white}$-$2.5\\
Haiku 4.5 & \hm{17.5} & \hm{52.5} & \cellcolor{negc!29!white}$-$35.0\\
\bottomrule
\end{tabular}
\end{minipage}
\end{table*}

\section{Formatting Cues in Weight Repair}
\label{app:precision}

\paragraph{Uniform-precision control.}
When every parameter is printed with the same precision, the display gives no clue about which entries are damaged. Rounding the whole network does not lower repair success for any primary model, and models leave intact networks unchanged in most cases (\mbox{Table}~\ref{tab:precision-uniform}).

\begin{table*}[tp]
\begin{minipage}[t]{0.44\textwidth}
\caption{\textbf{Uniform-precision control:} repair success and intact networks left correct (\%, 40 items per condition and model).}
\label{tab:precision-uniform}
\centering\footnotesize\heattable
\setlength{\tabcolsep}{4.4pt}
\begin{tabular}{@{}l ccc}
\toprule
Model & \hd{Full\\precision} & Rounded & \hd{Intact\\network}\\
\midrule
Opus 4.8 & \hm{60.0} & \hm{67.5} & \hm{87.5}\\
Sonnet 4.6 & \hm{67.5} & \hm{82.5} & \hm{85.0}\\
GPT-sol & \hm{87.5} & \hm{92.5} & \hm{100.0}\\
\bottomrule
\end{tabular}
\end{minipage}\hfill
\begin{minipage}[t]{0.52\textwidth}
\caption{\textbf{Visible and hidden pass rates} of writing and repair outputs (\%; gap in pp).}
\label{tab:hidden}
\centering\footnotesize\heattable
\setlength{\tabcolsep}{3.6pt}
\begin{tabular}{@{}l cccc}
\toprule
Method & Valid & Visible & Hidden & Gap\\
\midrule
One shot & \hm{95.9} & \hm{84.0} & \hm{73.0} & 10.9\\
$\le$10 feedback rounds & \hm{100.0} & \hm{100.0} & \hm{92.3} & 7.7\\
$\le$50 feedback rounds & \hm{100.0} & \hm{100.0} & \hm{94.4} & 5.6\\
Format validator & \hm{100.0} & \hm{100.0} & \hm{94.7} & 5.3\\
\bottomrule
\end{tabular}
\end{minipage}
\end{table*}

\paragraph{Preregistered localization study.}
Each of 160 networks per model has 42 parameters, three corrupted entries, and an edit budget of six, and success requires at least 90\% accuracy on hidden inputs; the secondary contrasts use up to 120 matched networks. Both arms print the damaged entries to two decimals. In the visible-trace arm the remaining weights keep full precision, and in the erased-trace arm they are rounded as well. A visible trace raises both success and the share of damaged entries that are edited. Giving the exact positions has a similar effect, and decoys printed with the same precision remove most of the gain (Table~\ref{tab:precision-trace}), so models use the trace to locate the damage. Sonnet 4.6 relies on it most: erasing the trace lowers its success from 76.2\% to 35.0\%, whereas GPT-sol stays above 96\% in both arms.

\begin{table*}[tp]
\caption{\textbf{Precision-trace study.} Top: differences in repair success between display conditions (pp). Bottom: success and corrupted entries edited (\%). Pooled: mean of the three models.}
\label{tab:precision-trace}
\centering\small\heattable
\setlength{\tabcolsep}{11pt}
\begin{tabular}{@{}l cccc}
\toprule
Contrast or measure & Opus 4.8 & Sonnet 4.6 & GPT-sol & \textbf{Pooled}\\
\midrule
Visible trace $-$ erased trace & \cellcolor{posc!14!white}$+$12.5 & \cellcolor{posc!34!white}$+$41.2 & \cellcolor{posc!7!white}$+$2.5 & \cellcolor{posc!18!white}$\boldsymbol{+}$\textbf{18.8}\\
Exact positions given $-$ erased trace & \cellcolor{posc!17!white}$+$16.7 & \cellcolor{posc!46!white}$+$59.2 & \cellcolor{negc!0!white}$-$0.8 & \cellcolor{posc!23!white}$\boldsymbol{+}$\textbf{25.0}\\
Subtle seven-decimal trace $-$ erased trace & \cellcolor{posc!10!white}$+$6.7 & \cellcolor{posc!14!white}$+$12.5 & \cellcolor{posc!0!white}$+$0.8 & \cellcolor{posc!10!white}$\boldsymbol{+}$\textbf{6.7}\\
Visible trace $-$ visible trace with decoys & \cellcolor{posc!14!white}$+$12.5 & \cellcolor{posc!21!white}$+$22.5 & \cellcolor{posc!0!white}$+$0.8 & \cellcolor{posc!13!white}$\boldsymbol{+}$\textbf{11.9}\\
\midrule
Success, visible trace & \hm{89.4} & \hm{76.2} & \hm{99.4} & \hmb{88.3}\\
Success, erased trace & \hm{76.9} & \hm{35.0} & \hm{96.9} & \hmb{69.6}\\
Corrupted entries edited, visible trace & \hm{93.3} & \hm{88.6} & \hm{98.3} & \hmb{93.4}\\
Corrupted entries edited, erased trace & \hm{51.0} & \hm{29.4} & \hm{46.9} & \hmb{42.4}\\
\bottomrule
\end{tabular}
\end{table*}

\section{Verification and Feedback: Additional Results}
\label{app:feedback}

\begin{figure*}[tp]
\centering
\includegraphics[width=\textwidth]{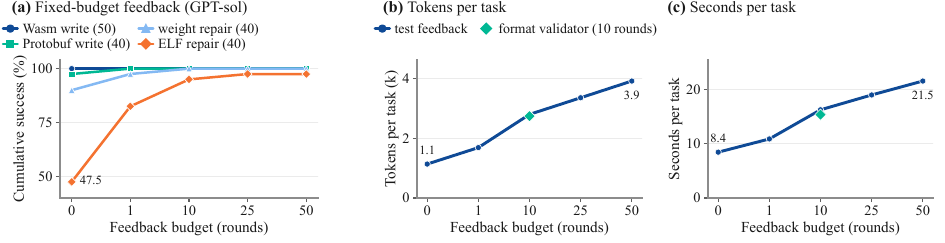}
\caption{\textbf{Feedback on the public-format suite and its cost.} \textbf{(a)} Cumulative success of GPT-sol by feedback budget (trajectories in parentheses). \textbf{(b, c)} Tokens and seconds per task by feedback budget for the 320 writing and repair tasks of Figure~\ref{fig:feedback}b.}
\label{fig:app-feedback}
\end{figure*}

\paragraph{Hidden tests and feedback cost.}
Table~\ref{tab:hidden} gives the visible and hidden pass rates behind Figure~\ref{fig:feedback}a. The one-shot row pools 2{,}172 \Write{} and \Repair{} outputs of the three primary models, and the other rows come from the feedback study with Opus 4.8 and Sonnet 4.6; the gap is the visible minus the hidden pass rate. Feedback narrows this gap from 10.9\,pp in one shot to 5.6\,pp after fifty rounds, and a format validator to 5.3\,pp. VM programs have separate public execution tests, and for binary records and encodings the visible check is format validity. Figure~\ref{fig:app-feedback} gives the cost of feedback: as the budget rises from zero to fifty rounds, tokens per task grow from about 1{,}100 to 3{,}900 and time from 8 to 22 seconds, far more slowly than the budget, because trajectories stop at the first success. The feedback reports test outcomes or format errors without revealing gold answers, unlike model-generated critique in Self-Refine or verbal memory in Reflexion \citep{madaan2023selfrefine,shinn2023reflexion}.

\paragraph{Rescue runs.}
Figure~\ref{fig:app-feedback}a reports a fixed-budget feedback study on four public-format tasks, in which every task reaches at least 97.5\% within 25 rounds, and Table~\ref{tab:rescue} reports the rescue runs on GPT-sol's main failure modes. The ELF-repair rescue evaluates 30 corruptions with up to ten rounds, and the ELF-writing rescue evaluates 50 items with up to 25 rounds; each item follows one trajectory.

\begin{table}[t]
\caption{\textbf{Rescue runs on GPT-sol failure modes} (cumulative success, \%; final round in parentheses).}
\label{tab:rescue}
\centering\footnotesize\heattable
\setlength{\tabcolsep}{3.3pt}
\begin{tabular}{@{}ll ccc}
\toprule
Task & Metric & Round 0 & Round 1 & Final\\
\midrule
ELF repair & hidden tests & \hm{63.3} & \hm{93.3} & \hm{100.0}\,{\scriptsize(10)}\\
ELF write & hidden tests & \hm{78.0} & \hm{86.0} & \hm{98.0}\,{\scriptsize(25)}\\
PNG write & pixels & \hm{43.3} & \hm{76.7} & \hm{100.0}\,{\scriptsize(10)}\\
PNG write & all CRCs & \hm{10.0} & \hm{43.3} & \hm{90.0}\,{\scriptsize(10)}\\
PNG read & full file & \hm{79.0} & \hm{97.0} & \hm{100.0}\,{\scriptsize(10)}\\
\bottomrule
\end{tabular}
\end{table}

\paragraph{PNG feedback.}
The PNG writing rescue uses a stored-mode reference with a valid uncompressed zlib block, and full validation recomputes every CRC over the chunk type and data \citep{pngspec}. Feedback takes pixel-correct images from 13 of 30 to 30 of 30 and fully valid files to 27 of 30; the three remaining errors are IDAT checksums. Field feedback on PNG reading names the fields judged wrong without giving offsets or values, and it raises full-file success from 79 to 100 of 100.

\section{Hash and Cipher Diagnostics}
\label{app:diagnostics}

The diagnostic tracks use the third operation slot for integrity and feasibility judgments (Table~\ref{tab:diagnostics}): a \Judge{} task asks whether a hash matches its data or whether a decryption is feasible. Neither Opus 4.8 nor Sonnet 4.6 computes a correct digest or ciphertext under the 400-token writing budget, consistent with the difficulty of multistep cryptographic computation \citep{wang2026aicrypto}, whereas both judge cipher feasibility with over 90\% accuracy. Exact computation over an artifact is thus the extreme case of the construction bottleneck in Section~\ref{sec:construction}.

\begin{table}[t]
\caption{\textbf{Hash and cipher diagnostics} (success, \%, 40 items per cell, rules supplied).}
\label{tab:diagnostics}
\centering\footnotesize\heattable
\setlength{\tabcolsep}{5pt}
\begin{tabular}{@{}ll cc}
\toprule
Track & Operation & Opus 4.8 & Sonnet 4.6\\
\midrule
Hash & \Read{} (identify) & \hm{25.0} & \hm{25.6}\\
 & \Write{} (digest) & \hm{0.0} & \hm{0.0}\\
 & \Judge{} (integrity) & \hm{42.5} & \hm{42.5}\\
\midrule
Cipher & \Read{} (container) & \hm{100.0} & \hm{0.0}\\
 & \Write{} (encrypt) & \hm{0.0} & \hm{0.0}\\
 & \Judge{} (feasibility) & \hm{92.5} & \hm{95.0}\\
\bottomrule
\end{tabular}
\end{table}

\section{Reproducibility and Provenance}
\label{app:repro}

\paragraph{Release and environment.}
Separate archives provide the generators, independent oracles, experiment runners, frozen inputs, saved calls, aggregate results, and offline scripts that recompute every table from frozen predictions without new model calls. Generation manifests and evaluation records link identifiers, format parameters, hashes, model labels, responses, and oracle outcomes, and the archive records partial evaluations and sanitized error diagnostics. Generation and scoring for the core board used Python 3.11.0, NumPy 1.26.4, Torch 2.0.1, SciPy 1.16.3, Pillow 10.0.1, protobuf 4.24.3, Wasmtime Python bindings 51.0.0, cryptography 49.0.0, and binutils 2.34 on Ubuntu 20.04, and model calls used Python 3.8.10 with OpenAI 2.2.0 and Anthropic 0.72.0. The public-format suite ran on Linux x86-64 with Python 3.11, WABT 1.0.41, Wasmtime 50.0.0, Clang 23.1.6, GNU \texttt{readelf} 2.34, and Bubblewrap 0.4.0. Its gradient-trained baseline fits a 32-hidden-unit ReLU network on eight training pairs for unary tasks and 20 for binary tasks, disjoint from the public examples and hidden tests, with 20{,}000 full-batch updates at learning rate 0.01.

\paragraph{Frozen data.}
Each canonical item is identified by a SHA-256 fingerprint \citep{fips1804}, and the released archive contains every model-visible input, saved call, and oracle outcome, so all reported numbers can be recomputed offline without new model calls.

\paragraph{Compute and licenses.}
Core API calls average 419.8/880.2 input/output tokens for Opus 4.8, 386.4/869.6 for Sonnet 4.6, and 335.1/787.6 for GPT-sol, with mean wall times of 9.97, 12.3, and 32.1 seconds; the estimated core cost at recorded list prices is about US\$151.6. All cases are synthetic and use public Base64, UTF-8, hash, CRC-32, and AES definitions \citep{rfc4648,rfc3629,fips1804,rfc1321,rfc1952,fips197}. Code is released under the MIT license and data under CC BY 4.0.

\section{Broader Impact and Ethics}
\label{app:ethics}

The benchmark uses synthetic artifacts and involves no human subjects or crowdsourced annotation. Executable artifacts are toy programs that run in evaluators with resource limits and no network access, and the cipher extension treats keyless decryption only as a feasibility judgment. Model responses were obtained through public APIs and used for evaluation, and the archived data were screened for credentials and private infrastructure metadata. Direct manipulation of executables and weights is dual use: the same ability supports binary patching, format repair, and model auditing, but also tampering. Our tasks are small and fully specified, and the independent validators we release are meant to make such capabilities easier to measure and to verify.

\end{document}